\documentclass{article}
\usepackage{iclr2027_conference,times}
\usepackage{graphicx}
\usepackage{xcolor}
\usepackage{wrapfig}
\usepackage{amsmath,amssymb,booktabs}
\usepackage{tabularx,array,longtable,multirow}
\usepackage{capt-of}
\usepackage{placeins}
\usepackage{float}
\usepackage{algorithm}
\usepackage[noend]{algpseudocode}
\usepackage[most]{tcolorbox}
\usepackage{needspace}
\newtcolorbox{paperprompt}[1][]{enhanced jigsaw,breakable,colback=white,colframe=black,
  boxrule=0.4pt,arc=0pt,outer arc=0pt,left=6pt,right=6pt,top=5pt,bottom=5pt,
  before skip=6pt,after skip=6pt,pad at break*=2mm,#1}
\usepackage{etoolbox}
\usepackage{hyperref}
\usepackage{url}
\let\cite\citep
\date{}
\iclrfinalcopy
\makeatletter
\patchcmd{\@maketitle}
  {\lhead{Published as a conference paper at ICLR 2027}}
  {\lhead{}}
  {}
  {\PackageError{SC2SE}{Could not remove the conference header}{Check the preprint layout.}}
\makeatother
\renewcommand{\headrulewidth}{0pt}
\hypersetup{
  pdfborder={0 0 0},
  pdftitle={Learning Reusable Skills from Self-Correction for Mathematical Reasoning},
  pdfauthor={Rui Zou, Yutao Zhu, Mengqi Wei, Ji-Rong Wen}
}

\author{
Rui Zou$^{1}$ \quad Yutao Zhu$^{1}$ \quad Mengqi Wei$^{2}$ \quad Ji-Rong Wen$^{1}$\thanks{Corresponding author.}\\[4pt]
\normalfont $^{1}$Gaoling School of Artificial Intelligence, Renmin University of China\\
\normalfont $^{2}$National Engineering Research Center of Educational Big Data,\\
\normalfont Central China Normal University\\[2pt]
\normalfont \texttt{\{zouruixyz, ytz, jrwen\}@ruc.edu.cn}\\
\normalfont \texttt{weimengqi@mails.ccnu.edu.cn}
}

\title{Learning Reusable Skills from\\Self-Correction for Mathematical Reasoning}
\makeatletter
\g@addto@macro\@maketitle{%
  \g@addto@macro\@thanks{%
    \footnotetext[0]{\textbf{Code}\enspace\url{https://github.com/TicusFFF/SC2SE}}}}
\makeatother
\begin{document}
\maketitle
\newcommand{\MainBaseMean}{42.2}
\newcommand{\MainInitialMean}{46.2}
\newcommand{\MainCorrectedMean}{62.2}
\newcommand{\MainInitialGain}{4.0}
\newcommand{\MainCorrectionGain}{16.0}
\newcommand{\MainBaselineGain}{11.2}
\newcommand{\MainBaselineMean}{51.0}
\newcommand{\MainFullGain}{20.0}
\newcommand{\MainMaxBaseGain}{26.5}
\newcommand{\MainRSIDisplayGain}{2.8}

\begin{abstract}
Recent advances in self-correction (SC) and self-improvement (SI) offer new ways to improve large language models' reasoning.
A natural approach is to accumulate correction experience as reusable skills to guide subsequent problem solving.
To this end, we propose Self-Correction to Self-Evolution (SC2SE), an agentic test-time learning framework for mathematical reasoning.
With model parameters frozen and without requiring ground-truth answers as learning feedback, SC2SE learns from its own verification and revision experience through four collaborating agents for problem solving, stepwise correction, skill evolution, and role calibration. These agents distill correction experience into skills; role calibration checks each skill's suitability for the solver role before and after skill aggregation, turning diagnoses of existing solutions into actionable guidance for subsequent problem solving.
The updated skill library guides the next round of problem solving (correction $\rightarrow$ skill accumulation $\rightarrow$ skill-assisted answering $\rightarrow$ further correction).
We conduct same-pool evaluation on four mainstream large language models and five public mathematics datasets.
With the learned skills, mean initial-answer accuracy (ACC) is \MainInitialGain{} percentage points higher than for the shared initial answers. After correction, the mean ACC of full SC2SE is \MainBaselineGain{} percentage points higher than the highest mean ACC among the baselines.
Together with component comparisons and process case studies, these results support the complementary roles of self-correction and skill accumulation: correction provides experience for skill learning, while accumulated skills guide the solver before correction.
\end{abstract}

\setlength{\textfloatsep}{6pt plus 2pt minus 2pt}
\setlength{\intextsep}{6pt plus 2pt minus 2pt}

\section{Introduction}

Recent advances in self-correction (SC) and self-improvement (SI) offer new ways to improve large language models' reasoning~\cite{song2025progco,zelikman2024stop}. Self-correction improves the current answer through verification and feedback-guided revision, while self-improvement research emphasizes accumulating and reusing strategies developed during problem solving to support subsequent answers~\cite{suzgun2026dynamic,zhang2026ace}. For mathematical tasks involving multi-step derivations, condition handling, and precise computation, the former may improve the current solution's quality, while the latter may yield transferable problem-solving strategies.

\begin{wrapfigure}{R}{0.46\textwidth}
\centering
\includegraphics[width=\linewidth]{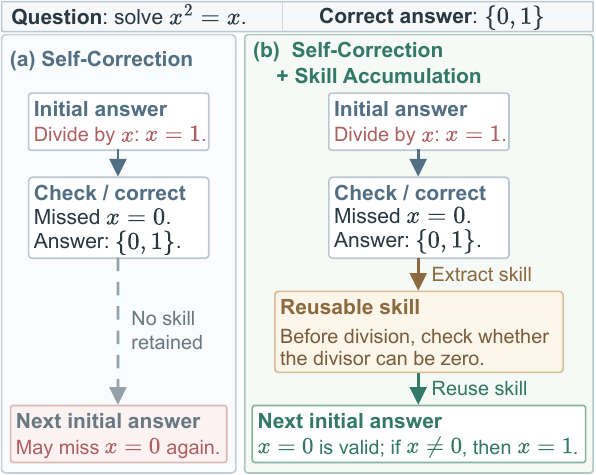}
\caption{Self-correction with and without skill accumulation.}
\label{fig:sc2se-intro}
\end{wrapfigure}
Existing research has explored both self-correction and experience accumulation. For self-correction, generation-time interventions, self-correction training, and tool-based or programmatic feedback provide different routes to improved reasoning~\cite{gao2026oncemore,kumar2025score,gou2024critic,song2025progco}, with effectiveness depending on the feedback source and evaluation conditions~\cite{huang2024selfcorrect,kamoi2024selfcorrection}. Related studies also examine error-step identification and revision given error information as separate capabilities~\cite{tyen2024errors,zheng2025processbench}. For experience accumulation, Reflexion and ExpeL support subsequent attempts through reflective memory and natural-language experience, respectively~\cite{shinn2023reflexion,zhao2023expel}, while LEAP identifies errors in few-shot examples with reference answers and distills principles~\cite{zhang2024leap}. Dynamic Cheatsheet and EvoLib explore the continual extraction and maintenance of memories or skills~\cite{suzgun2026dynamic,xu2026evolib}. ReasoningBank and Agentic Context Engineering (ACE) accumulate and reuse problem-solving experience through reasoning memories and playbooks, respectively~\cite{ouyang2026reasoningbank,zhang2026ace}.

These studies show that verification, feedback, and experience reuse can all improve reasoning. Building on these findings, we explore integrating stepwise mathematical correction with skill accumulation, transforming diagnostic and revision experience into reusable skills for subsequent problem solving. The rationale is that stepwise verification provides fine-grained evaluation signals for intermediate reasoning steps~\cite{lightman2023verify}, and accurate error-location information helps models correct reasoning errors~\cite{tyen2024errors}. Stepwise correction also provides information about error causes and revisions that can be distilled into actionable rules for current and subsequent problems. In Figure~\ref{fig:sc2se-intro}, the process on the left verifies and revises the current answer. The process on the right additionally accumulates correction experience as reusable skills for subsequent answers and continually updates them with new verification and correction experience.

Turning this experience into reusable skills further requires a shift from the corrector's perspective to the solver's. Correction feedback explains what went wrong in an existing solution, whereas the solver must determine what action to take from the problem conditions. For example, the diagnosis in Figure~\ref{fig:sc2se-intro}, ``this division omitted the zero case,'' must become ``before dividing by an expression containing an unknown, check the zero case'' to provide actionable guidance for subsequent problem solving. Newly extracted skills must also remain suitable for the solver role after aggregation and rewriting with the existing library.

We therefore propose Self-Correction to Self-Evolution (SC2SE), a test-time learning framework in which four agents collaborate to connect stepwise correction, experience transformation, and skill-assisted answering. First, the \textbf{solver agent} generates a solution with the current skill library. The \textbf{stepwise correction agent} then performs stepwise programmatic checks, invokes mathematical tools when needed, generates feedback, and revises the solution. Using this evidence for skill learning, the \textbf{skill evolution agent} combines the current round's correction experience with existing skills to distill problem-solving guidance and propose library updates. Aggregation and maintenance reconcile duplicate or conflicting guidance while retaining relevant applicability conditions. The \textbf{role calibration agent} then checks each new proposal before aggregation for direct usability by the solver, revises statements that depend on current verification findings or the correction process, and discards entries that remain unsuitable. Because aggregation merges and rewrites guidance, the agent rechecks its suitability for the solving stage afterward.
The updated skill library guides the next round of problem solving (correction $\rightarrow$ skill accumulation $\rightarrow$ skill-assisted answering $\rightarrow$ further correction). With model parameters frozen, the framework updates an external skill library using verification and revision experience; ground-truth answers are used only for independent scoring of experimental results.

We conduct same-pool test-time learning experiments on four mainstream large language models and five public mathematics datasets, evaluating both skill-assisted initial answers and the same answers after further correction. With the learned skills, mean initial-answer accuracy (ACC) is \MainInitialGain{} percentage points higher than for the shared initial answers. After correction, the mean ACC of full SC2SE is \MainBaselineGain{} percentage points higher than the highest mean ACC among the baselines. With DeepSeek Flash, leave-one-dataset-out skill-assisted initial answers achieve 60.0\% ACC, versus 52.9\% for Base (Appendix~\ref{app:s5-transfer}).

Our main contributions are as follows: (1) We propose SC2SE, which combines stepwise mathematical correction with skill accumulation and reuse. With model parameters frozen and without ground-truth answers as learning feedback, SC2SE updates its skill library at test time, turning correction experience into guidance for subsequent answers. (2) We combine experience distillation with role calibration before and after skill aggregation to transform diagnoses of existing solutions into guidance the solver can apply based on problem conditions, while preserving the skills' suitability for the solver role after aggregation and rewriting. (3) Experiments show that skill-assisted initial answers are more accurate on average than the shared initial answers, and that mean accuracy after further correction exceeds that of all compared baselines. Component comparisons and process case studies support the complementary roles of self-correction and skill accumulation; leave-one-dataset-out evaluation further supports skill transfer across mathematics datasets.

\WFclear
\FloatBarrier

\section{Related Work}
\label{sec:s5-related-work}

Our work relates to self-correction, test-time learning, and collaborative agent reasoning.

\noindent\textbf{Self-correction.} Research primarily considers feedback sources and verification granularity. Self-generated feedback, tool feedback, and programmatic verification support different revision procedures: Self-Refine iteratively revises answers using self-generated feedback, CRITIC introduces external tool feedback, and ProgCo organizes checks through verification pseudoprograms while jointly revising answers and verification programs~\cite{madaan2023selfrefine,gou2024critic,song2025progco}. Program execution and tool use also support problem solving: PAL passes generated programs to an interpreter, while ToRA combines natural-language reasoning with tool calls~\cite{gao2023pal,gou2024tora}. Verification has expanded from candidate-solution ranking and outcome feedback to step-level process supervision~\cite{cobbe2021gsm8k,uesato2022process}, including process reward models trained on human-annotated or automatically constructed data~\cite{lightman2023verify,wang2024mathshepherd}. Error identification and answer revision are connected but distinct stages. Tyen et al. evaluate them separately and show that accurate error locations facilitate subsequent revision~\cite{tyen2024errors}, while ProcessBench evaluates identification of the first erroneous step~\cite{zheng2025processbench}.

\noindent\textbf{Test-time learning.} Test-time learning studies how models use test-time feedback and experience to improve subsequent answers. Related work addresses experience representation and reuse, continual maintenance, and update optimization. For representation and reuse, trajectories are organized into reflective memories or natural-language experience~\cite{shinn2023reflexion,zhao2023expel}. Other representations include reasoning modules and thought templates~\cite{zhou2024selfdiscover,yang2024buffer}, code skills and workflows~\cite{wang2024voyager,wang2025awm}, and retrievable subproblem--subprocedure knowledge~\cite{wu2026reasoningmemory}. For continual maintenance, Dynamic Cheatsheet stores and reuses strategies, code snippets, and problem-solving experience, while ACE maintains playbooks through generation, reflection, and curation. ReasoningBank and EvoLib extract reasoning strategies or skills from problem-solving experience and continually update their memories or knowledge libraries~\cite{suzgun2026dynamic,zhang2026ace,ouyang2026reasoningbank,xu2026evolib}. For update optimization, language critiques, candidate scoring, and reflection on execution trajectories are used to improve prompts~\cite{pryzant2023protegi,yang2024opro,agrawal2026gepa}. TextGrad propagates language feedback through a computation graph~\cite{yuksekgonul2025textgrad}. These methods operate under their respective feedback conditions: for example, LEAP derives principles from errors on examples with reference answers, while Training-Free GRPO compares groups of trajectories and accumulates experience using a small dataset with ground-truth answers~\cite{zhang2024leap,cai2025trainingfreegrpo}.

\noindent\textbf{Collaborative agent reasoning.} Related work focuses on interaction organization and reasoning improvement. For interaction organization, ReAct connects reasoning, actions, and external observations~\cite{yao2023react}. Multi-agent frameworks further coordinate roles through conversational mechanisms or standardized workflows, such as AutoGen's customizable conversations and MetaGPT's workflows and intermediate-result checks~\cite{wu2023autogen,hong2024metagpt}. To improve reasoning, multi-round debate combines judgments through interactions among model instances~\cite{du2023debate}, while MAgICoRe uses step-level reward feedback to organize coarse-grained answer aggregation and fine-grained multi-agent revision~\cite{chen2025magicore}. We further investigate how experience from stepwise mathematical correction can be transformed into reusable, continually updatable skills for the solving stage.

\section{Method}
\begin{figure}[!tbp]
\centering
\includegraphics[width=\textwidth]{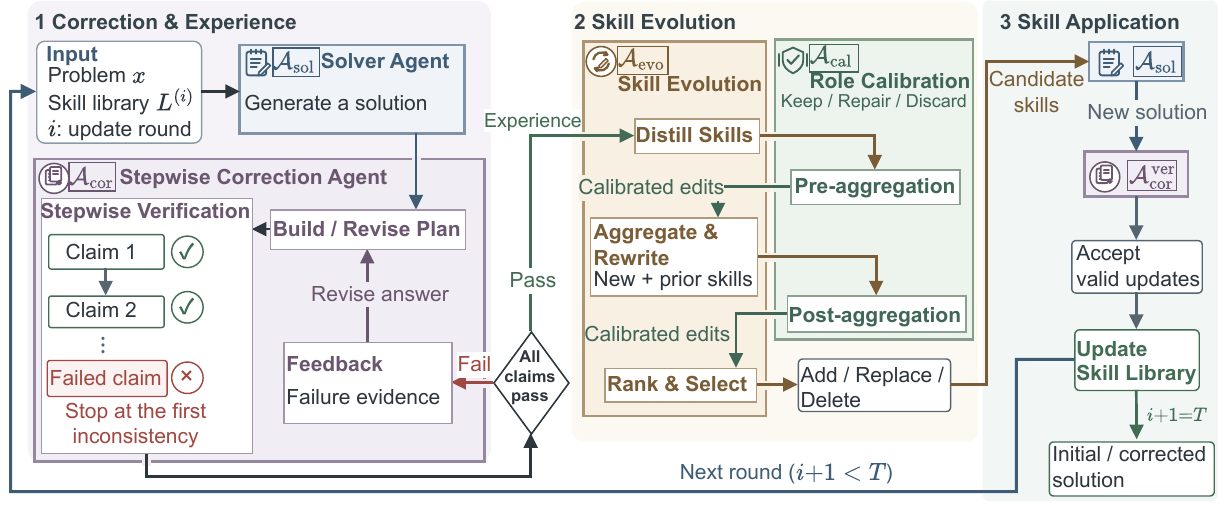}
\caption{Overview of the SC2SE framework.}
\label{fig:s5-framework}
\end{figure}
As shown in Figure~\ref{fig:s5-framework}, SC2SE uses three stages to transform current-answer correction experience into reusable skills for subsequent answers. Pseudocode is provided in Appendix~\ref{app:s5-algorithm}.

\textbf{Stage 1}: correction and experience acquisition. The solver agent $\mathcal{A}_{\mathrm{sol}}$ generates a solution with the current skill library. The stepwise correction agent $\mathcal{A}_{\mathrm{cor}}$ follows a verification plan, gathers evidence with mathematical tools as needed, and revises the solution using feedback until verification passes or the correction budget is exhausted. The resulting experience feeds skill evolution. \textbf{Stage 2}: skill evolution. The skill evolution agent $\mathcal{A}_{\mathrm{evo}}$ distills problem-solving guidance from the current round's experience and aggregates and rewrites it with existing skills. The role calibration agent $\mathcal{A}_{\mathrm{cal}}$ checks each skill's suitability for solving before and after aggregation, rewriting statements tied to current verification findings as actionable guidance for the solver. Edits selected within the per-round proposal limit add, replace, or delete skills to form a candidate library. \textbf{Stage 3}: skill application. The same solver generates new initial answers with the candidate library; the stepwise correction agent checks them in verification-only mode and records the results. Valid updates passing role calibration, proposal selection, and structural checks are accepted. The figure's bottom loop uses the updated library for the next answering round and new verification and correction experience for further skill updates. After all $T$ skill-update rounds, the final library $L^{(T)}$ is fixed, and skill-assisted initial answers and their further-corrected counterparts are evaluated separately. Additionally, model parameters remain frozen at test time, and skill learning uses no ground-truth answers.

\subsection{Correction and Experience Acquisition}
\label{sec:s5-forward}

Let $x$ denote a problem, $y$ a generated solution, and $a$ the answer extracted from that solution. Let $L^{(i)}$ denote the skill library after $i$ updates, with $L^{(0)}=\varnothing$. For $i=0,\ldots,T-1$, round $i+1$ collects solving and correction trajectories with $L^{(i)}$ fixed, then updates the library once trajectory collection is complete.

During problem solving, the current skill library $L^{(i)}$ is included as guidance in the system prompt, while the problem is provided separately. The model generates a complete solution and extracts an answer:
\let\scEquationLabel\label
\begin{equation}
\bigl(y_0,a_0\bigr)=\mathcal{A}_{\mathrm{sol}}(x;L^{(i)}),
\qquad
\tau_x^{(i)}=\mathcal{A}_{\mathrm{cor}}^{\mathrm{corr}}(x,y_0,a_0).
\label{eq:s5-experience}
\scEquationLabel{eq:s5-correction-trajectory}
\end{equation}
Here, $(y_0,a_0)$ is the initial answer, and $(y_k,a_k)$ is the solution and extracted answer after the $k$th revision. In the first round, a matching shared initial answer $(y_0,a_0)$ is reused when available. The correction agent then receives the problem, initial solution, and extracted answer, and alternates between verification and revision within the allotted correction rounds to produce a trajectory.
The superscript $\mathrm{corr}$ denotes verification--revision mode. The trajectory $\tau_x^{(i)}$ records verification, feedback, and revision for this problem in the current round, terminating when verification passes or the round budget is exhausted. If verification has not passed when the correction budget is exhausted, the latest solution is returned as the final output.
The correction agent first constructs a verification plan, then checks the solution's key mathematical claims in the specified order. It invokes mathematical tools when precise computation, symbolic derivation, or enumeration is needed. At the first inconsistency, it stops subsequent checks and generates feedback and a complete revised solution. If feedback arises from an inadequate verification plan, revision may retain the original solution and explain why. During re-verification, the plan is rebuilt if the answer changes and revised if it remains unchanged. If an execution error prevents verification, the current solution is retained and the trajectory is excluded from experience distillation.

Each trajectory's success/failure label is determined by the complete self-verification result for its initial answer and remains fixed. Trajectories that pass verification are used to extract candidate strategies; those that fail, together with their revisions, are used to identify error patterns and responses. The complete record contains the problem, skill library used, initial answer, verification plan, execution evidence, judgment, feedback, and revision results.

\subsection{Experience Transformation and Skill Optimization}
\label{sec:s5-optimization}

Correction feedback explains what went wrong on the current problem, whereas skills must guide the solver's actions in similar situations. Transforming experience therefore requires a shift from the corrector's checking perspective to the solver's action perspective: retaining reusable mathematical content and applicability conditions while rewriting statements that depend on findings from the current verification or the internal correction process.

Skill-library maintenance builds on budget-constrained structured editing~\cite{yang2026skillopt}. We further use stepwise verification and revision evidence to drive proposals and introduce role calibration before and after aggregation. Pre-aggregation calibration aligns new proposals with the solving stage. Since aggregation with the existing library may merge or rewrite skills, post-aggregation calibration checks their intended role again to prevent the integrated guidance from depending on the correction process.

We first extract an evidence set $D^{(i)}$ from the current round's trajectories, including problems, initial answers, verification signals, feedback, and revisions, while retaining trajectory provenance and success/failure labels. Internal verification programs and tool logs are stored separately in the raw records. Selective compression is triggered only when the full request reaches the context-length threshold: key evidence, including the problem, extracted answer, verification signal, and first feedback item, is preserved verbatim, while longer initial, revised, and final solutions serve as compressible supporting material. The original trajectories are retained separately.

After reflection conditioned on the current library, proposals are calibrated before and after aggregation, then selected for editing:
\begin{equation}
\begin{aligned}
E_{\mathrm{ref}}^{(i)}&=\mathcal{A}_{\mathrm{cal}}\!\left(
       \mathcal{A}_{\mathrm{evo}}^{\mathrm{reflect}}(D^{(i)};L^{(i)});L^{(i)}\right),\\
E_{\mathrm{merge}}^{(i)}&=\mathcal{A}_{\mathrm{cal}}\!\left(
       \mathcal{A}_{\mathrm{evo}}^{\mathrm{merge}}(E_{\mathrm{ref}}^{(i)};L^{(i)});L^{(i)}\right),\\
E_{\mathrm{sel}}^{(i)}&=\mathcal{A}_{\mathrm{evo}}^{\mathrm{rank}}(E_{\mathrm{merge}}^{(i)};L^{(i)},b_i).
\end{aligned}
\label{eq:s5-edit}
\end{equation}

All three $E$ terms denote sequences of structured edit proposals associated with library $L^{(i)}$. Here, $E_{\mathrm{ref}}^{(i)}$ contains the preliminary proposals after reflection and calibration, $E_{\mathrm{merge}}^{(i)}$ contains proposals aggregated with the existing library and calibrated again, and $E_{\mathrm{sel}}^{(i)}$ contains the selected proposals. Both calls to $\mathcal{A}_{\mathrm{cal}}$ take an edit-proposal sequence and the current library context as input and return a calibrated edit-proposal sequence.

The parameter $b_i$ is the maximum number of edit proposals in round $i+1$, so $\lvert E_{\mathrm{sel}}^{(i)}\rvert\le b_i$. All proposals are retained when their number is within this limit; otherwise, the skill evolution model prioritizes them based on the current library and proposals. Each proposal may contain multiple skills and retains its operation type, target, and provenance information. The selected addition, replacement, or deletion operations are executed programmatically after structural validity checks, yielding a candidate library $L^{(i)\prime}$.

\begin{wrapfigure}[8]{r}{0.50\textwidth}
\centering
\setlength{\fboxsep}{2.5pt}
\fbox{%
\begin{minipage}{0.45\textwidth}
\textbf{Illustration: Correction $\rightarrow$ reusable skill.}\par
{\small
\textbf{Problem:} $z^2=z$, $z\in\mathbb{R}$.\par
\textbf{Initial:} divide by $z$ $\Rightarrow$ $\{1\}$ (misses $z=0$).\par
\textbf{Correction:} $z(z-1)=0$ $\Rightarrow$ $\{0,1\}$.\par
\textbf{Skill:} ``Before division, check the zero case.''\par
\textbf{Next problem:} $w^2=2w$.\par
\textbf{With skill:} $w(w-2)=0$ $\Rightarrow$ $\{0,2\}$ $\checkmark$.\par}
\end{minipage}%
}
\end{wrapfigure}
Reflection distills feedback on individual problems into reusable mathematical knowledge, problem-solving strategies, or self-checking procedures. Each skill is recorded independently with a title and complete guidance, forming the smallest unit of content checking. $\mathcal{A}_{\mathrm{cal}}$ checks whether each item of guidance can be used during problem solving based on the problem conditions: suitable skills are retained, repairable skills are revised and rechecked, and those that remain unsuitable are discarded.

\WFclear
Let $c_{\mathrm{cal}}(s)$ denote the calibration agent's internal processing of a single skill $s$:
\begin{equation}
c_{\mathrm{cal}}(s)=
\begin{cases}
s, & \text{the original skill passes the role check},\\
\widetilde{s}, & \text{the original fails, but the revision passes rechecking},\\
\bot, & \text{repair is infeasible or the revision still fails}.
\end{cases}
\label{eq:s5-role-calibration}
\end{equation}
Here, $\widetilde{s}$ is the revised skill and $\bot$ denotes rejection. The function $c_{\mathrm{cal}}$ specifies the rule for a single skill, while $\mathcal{A}_{\mathrm{cal}}$ organizes these operations at the edit-proposal level. Calibrated skills are inserted back into their original proposals, preserving the corresponding operation types and targets. An addition or replacement proposal is removed if all its skills are rejected. Pure deletion operations are handled through structural checks.

Pre-aggregation calibration checks whether new proposals are solver-oriented; post-aggregation calibration checks for role drift introduced by merging or rewriting. A previous passing result can be reused for skills with identical content. Aggregation reconciles redundancy and conflicts with the existing library, while role calibration keeps skills suitable for the solving stage.

\subsection{Skill Application and Library Updates}
\label{sec:s5-selection}

For the candidate library $L^{(i)\prime}$, we use the same prompting procedure and call $\mathcal{A}_{\mathrm{sol}}(x;L^{(i)\prime})$ on the same evaluation pool to generate initial answers $(y_0,a_0)$. We then call $\mathcal{A}_{\mathrm{cor}}^{\mathrm{ver}}(x,y_0,a_0)$ to fully verify each initial answer once and record the result. The superscript $\mathrm{ver}$ denotes verification-only mode, which returns the same type of trajectory record as $\mathrm{corr}$ mode, but with an empty revision record.

After verification, valid updates are accepted, and the candidate becomes the library used in the next round. Edit execution and library updates are expressed as:
\begin{equation}
L^{(i)\prime}=\operatorname{Apply}\!\left(L^{(i)},E_{\mathrm{sel}}^{(i)}\right),
\qquad L^{(i+1)}=L^{(i)\prime}.
\label{eq:s5-acceptance}
\end{equation}
Here, $\operatorname{Apply}$ programmatically applies the selected structured edits to the existing library. If the valid edit set is empty, $L^{(i+1)}=L^{(i)}$.

\par\begingroup\noindent\ignorespaces
The calibration agent first checks new or revised skills using Eq.~\eqref{eq:s5-role-calibration}. The program then checks the type and target of the selected edits (Algorithm~\ref{alg:s5-complete}). A valid edit in Eq.~\eqref{eq:s5-acceptance} is one that passes these checks and can be applied to the current library. After the solver generates initial answers using the candidate library, the system verifies them problem by problem and records the results to track performance across rounds. Even if some answers fail verification or the pass rate falls relative to the previous round, the system still uses the candidate library in the next round as long as there is a valid edit.
\par\endgroup

After all updates, the final library $L^{(T)}$ is fixed, and skill-assisted initial answers and their further-corrected counterparts are evaluated separately.
For each evaluation problem, the outputs of the two stages are:
\begin{equation}
(y_{\mathrm{init}},a_{\mathrm{init}})
=\mathcal{A}_{\mathrm{sol}}(x;L^{(T)}),
\qquad
(y_{\mathrm{corr}},a_{\mathrm{corr}})
=\operatorname{Final}\!\left(
\mathcal{A}_{\mathrm{cor}}^{\mathrm{corr}}(x,y_{\mathrm{init}},a_{\mathrm{init}})\right).
\label{eq:s5-final-evaluation}
\end{equation}
$\operatorname{Final}$ extracts the complete solution and its extracted answer at trajectory termination; if no revision occurred, it returns the initial answer. These two outputs correspond to the skill-assisted initial and further-corrected results reported in the experiments.

\FloatBarrier
\section{Experiments}
\label{sec:s5-experiments}

We evaluate SC2SE on four base models and five mathematics datasets, examining overall performance, the complementary roles of skill accumulation and correction, and the process of transforming and reusing experience.

\subsection{Experimental Setup}
\label{sec:s5-exp-setup}

\paragraph{Datasets, models, and baselines.}
We use five public mathematics datasets. AIME 2024 (A24)~\cite{huggingfaceh42025aime2024} and AIME 2025 (A25)~\cite{yentinglin2025aime} emphasize multi-step reasoning and precise computation. BRUMO 2025 (B25) and HMMT February 2025 (HM)~\cite{balunovic2025matharena} cover competition topics in algebra, geometry, combinatorics, and number theory. AMO-Bench (AM)~\cite{an2025amobench} provides more challenging Olympiad-level mathematical reasoning problems. For A24, we use Hugging Face H4's dataset; Hochlehnert et al. discuss evaluation reproducibility~\cite{hochlehnert2025soberreasoning}. We use 30 problems from each of the first four datasets and all 50 problems from AM. The base models are DeepSeek-V4.1-Flash (DeepSeek Flash)~\cite{deepseek2026v41flash}, DeepSeek-V4-Pro (DeepSeek Pro), Qwen3.6-35B-A3B (Qwen 35B)~\cite{qwen2026qwen36fp8}, and GPT-5.6-Luna (GPT Luna). Each model maintains a separate skill library for each dataset.

Table~\ref{tab:s5-main-four-models} groups outputs by how they are produced. For natural-language correction, Reflex uses ProgCo's basic reflection configuration~\cite{song2025progco}; Self-Refine iteratively revises answers using self-generated feedback~\cite{madaan2023selfrefine}; Self-Reflection follows Reflexion in using self-reflective feedback to guide revision~\cite{shinn2023reflexion}; and CheckList guides revision through checklists~\cite{cook2024ticking}. Self-Consistency selects an answer by voting across independently sampled reasoning paths~\cite{wang2022selfconsistency}. For programmatic verification, ProgCo checks answers using verification pseudoprograms and jointly revises answers and verification programs, while ProgCo-Py enables Python execution feedback within this procedure~\cite{song2025progco}.

Dynamic Cheatsheet~\cite{suzgun2026dynamic} and ACE~\cite{zhang2026ace} accumulate experience in a continually updated memory and a playbook, respectively. TrigReason, SpecReason and ConciseHint guide reasoning during generation~\cite{zhao-etal-2026-trigreason,pan2025specreason,tang-etal-2025-concisehint}. In our experiments, Dynamic Cheatsheet uses a cumulative configuration without ground-truth feedback, whereas ACE updates its experience using ground-truth feedback. SC2SE learns skills from its own verification and correction, using ground-truth answers only for evaluation.

\paragraph{Test-time adaptation and evaluation.}
In the main experiments, SC2SE starts from an empty library $L^{(0)}$ and performs four skill-update rounds on each dataset. Skill learning and evaluation use the same fixed problem pool. After four rounds, the final library $L^{(4)}$ is fixed, and skill-assisted initial answers and their further-corrected counterparts are evaluated separately.

\paragraph{Evaluation procedure and metrics.}
We report accuracy (ACC). Each model's results are aggregated across the five datasets with weights proportional to problem counts. Mean in the main table is the equally weighted average of the four model ACCs; gains are reported in percentage points.
$\mathrm{SC2SE}_{\mathrm{init}}$ denotes initial answers generated with the final skill library, and $\mathrm{SC2SE}_{\mathrm{corr}}$ denotes the same answers after further verification and any necessary correction. The main experiment compares final ACC under each method's prescribed procedure. Scoring, shared-initial-answer reuse, and runtime configurations are detailed in Appendix~\ref{app:s5-protocol}. Each method uses the computational budget configured for its own procedure; SC2SE's skill-learning and correction costs are reported in Appendix~\ref{app:s5-cost}.

\subsection{Main Results}
\label{sec:s5-main-results}

\begin{figure}[!tb]
\centering
{\centering
\captionof{table}{Accuracy (\%) across four models and five mathematics datasets.}
\label{tab:s5-main-four-models}
\label{tab:s5-main-three-models}
\par\vspace{3pt}
\begingroup\fontsize{9.5}{12}\selectfont\setlength{\tabcolsep}{0pt}\renewcommand{\arraystretch}{1.20}
\begin{tabular*}{\linewidth}{@{}>{\centering\arraybackslash}p{.118\linewidth}@{\hspace{3pt}}>{\raggedright\arraybackslash}p{\dimexpr.210\linewidth-3pt\relax}*{5}{>{\centering\arraybackslash}p{.1344\linewidth}}@{}}
\toprule
Group & Method & \shortstack{DeepSeek\\V4.1-Flash} & \shortstack{DeepSeek\\V4-Pro} & \shortstack{Qwen3.6\\35B-A3B} & \shortstack{GPT-5.6\\Luna} & Mean \\
\midrule
Baseline & Base & \makebox[48pt][l]{\makebox[22pt][r]{52.9}\textsubscript{\,\scriptsize }} & \makebox[48pt][l]{\makebox[22pt][r]{38.8}\textsubscript{\,\scriptsize }} & \makebox[48pt][l]{\makebox[22pt][r]{53.5}\textsubscript{\,\scriptsize }} & \makebox[48pt][l]{\makebox[22pt][r]{23.5}\textsubscript{\,\scriptsize }} & \makebox[48pt][l]{\makebox[22pt][r]{42.2}\textsubscript{\,\scriptsize }} \\
\midrule
\multirow{6}{*}{{\footnotesize\shortstack{Experience\\and process\\guidance}}} & Dynamic Cheatsheet & \makebox[48pt][l]{\makebox[22pt][r]{55.9}\textsubscript{\,\scriptsize \textcolor[HTML]{287A54}{+2.9}}} & \makebox[48pt][l]{\makebox[22pt][r]{\textbf{44.7}}\textsubscript{\,\scriptsize \textcolor[HTML]{287A54}{+5.9}}} & \makebox[48pt][l]{\makebox[22pt][r]{51.2}\textsubscript{\,\scriptsize \textcolor[HTML]{B64242}{-2.4}}} & \makebox[48pt][l]{\makebox[22pt][r]{15.9}\textsubscript{\,\scriptsize \textcolor[HTML]{B64242}{-7.6}}} & \makebox[48pt][l]{\makebox[22pt][r]{41.9}\textsubscript{\,\scriptsize \textcolor[HTML]{B64242}{-0.3}}} \\
 & ACE & \makebox[48pt][l]{\makebox[22pt][r]{54.1}\textsubscript{\,\scriptsize \textcolor[HTML]{287A54}{+1.2}}} & \makebox[48pt][l]{\makebox[22pt][r]{\textbf{44.7}}\textsubscript{\,\scriptsize \textcolor[HTML]{287A54}{+5.9}}} & \makebox[48pt][l]{\makebox[22pt][r]{52.4}\textsubscript{\,\scriptsize \textcolor[HTML]{B64242}{-1.2}}} & \makebox[48pt][l]{\makebox[22pt][r]{22.4}\textsubscript{\,\scriptsize \textcolor[HTML]{B64242}{-1.2}}} & \makebox[48pt][l]{\makebox[22pt][r]{\textit{43.4}}\textsubscript{\,\scriptsize \textcolor[HTML]{287A54}{+1.2}}} \\
 & TrigReason & \makebox[48pt][l]{\makebox[22pt][r]{54.1}\textsubscript{\,\scriptsize \textcolor[HTML]{287A54}{+1.2}}} & \makebox[48pt][l]{\makebox[22pt][r]{37.1}\textsubscript{\,\scriptsize \textcolor[HTML]{B64242}{-1.8}}} & \makebox[48pt][l]{\makebox[22pt][r]{\textit{53.5}}\textsubscript{\,\scriptsize \textcolor[HTML]{697985}{0.0}}} & \makebox[48pt][l]{\makebox[22pt][r]{\textit{24.1}}\textsubscript{\,\scriptsize \textcolor[HTML]{287A54}{+0.6}}} & \makebox[48pt][l]{\makebox[22pt][r]{42.2}\textsubscript{\,\scriptsize \textcolor[HTML]{697985}{0.0}}} \\
 & SpecReason & \makebox[48pt][l]{\makebox[22pt][r]{\textit{56.5}}\textsubscript{\,\scriptsize \textcolor[HTML]{287A54}{+3.5}}} & \makebox[48pt][l]{\makebox[22pt][r]{37.6}\textsubscript{\,\scriptsize \textcolor[HTML]{B64242}{-1.2}}} & \makebox[48pt][l]{\makebox[22pt][r]{50.6}\textsubscript{\,\scriptsize \textcolor[HTML]{B64242}{-2.9}}} & \makebox[48pt][l]{\makebox[22pt][r]{22.4}\textsubscript{\,\scriptsize \textcolor[HTML]{B64242}{-1.2}}} & \makebox[48pt][l]{\makebox[22pt][r]{41.8}\textsubscript{\,\scriptsize \textcolor[HTML]{B64242}{-0.4}}} \\
 & ConciseHint & \makebox[48pt][l]{\makebox[22pt][r]{55.3}\textsubscript{\,\scriptsize \textcolor[HTML]{287A54}{+2.4}}} & \makebox[48pt][l]{\makebox[22pt][r]{34.7}\textsubscript{\,\scriptsize \textcolor[HTML]{B64242}{-4.1}}} & \makebox[48pt][l]{\makebox[22pt][r]{43.5}\textsubscript{\,\scriptsize \textcolor[HTML]{B64242}{-10.0}}} & \makebox[48pt][l]{\makebox[22pt][r]{16.5}\textsubscript{\,\scriptsize \textcolor[HTML]{B64242}{-7.1}}} & \makebox[48pt][l]{\makebox[22pt][r]{37.5}\textsubscript{\,\scriptsize \textcolor[HTML]{B64242}{-4.7}}} \\
\cmidrule(l){2-7}
 & SC2SE\textsubscript{init} (Ours) & \makebox[48pt][l]{\makebox[22pt][r]{\textbf{58.8}}\textsubscript{\,\scriptsize \textcolor[HTML]{287A54}{+5.9}}} & \makebox[48pt][l]{\makebox[22pt][r]{\textit{44.1}}\textsubscript{\,\scriptsize \textcolor[HTML]{287A54}{+5.3}}} & \makebox[48pt][l]{\makebox[22pt][r]{\textbf{55.9}}\textsubscript{\,\scriptsize \textcolor[HTML]{287A54}{+2.4}}} & \makebox[48pt][l]{\makebox[22pt][r]{\textbf{25.9}}\textsubscript{\,\scriptsize \textcolor[HTML]{287A54}{+2.4}}} & \makebox[48pt][l]{\makebox[22pt][r]{\textbf{46.2}}\textsubscript{\,\scriptsize \textcolor[HTML]{287A54}{+4.0}}} \\
\midrule
\multirow{8}{*}{{\footnotesize\shortstack{Answer\\revision and\\selection}}} & Reflex & \makebox[48pt][l]{\makebox[22pt][r]{60.6}\textsubscript{\,\scriptsize \textcolor[HTML]{287A54}{+7.6}}} & \makebox[48pt][l]{\makebox[22pt][r]{38.8}\textsubscript{\,\scriptsize \textcolor[HTML]{697985}{0.0}}} & \makebox[48pt][l]{\makebox[22pt][r]{56.5}\textsubscript{\,\scriptsize \textcolor[HTML]{287A54}{+2.9}}} & \makebox[48pt][l]{\makebox[22pt][r]{31.8}\textsubscript{\,\scriptsize \textcolor[HTML]{287A54}{+8.2}}} & \makebox[48pt][l]{\makebox[22pt][r]{46.9}\textsubscript{\,\scriptsize \textcolor[HTML]{287A54}{+4.7}}} \\
 & Self-Refine & \makebox[48pt][l]{\makebox[22pt][r]{62.4}\textsubscript{\,\scriptsize \textcolor[HTML]{287A54}{+9.4}}} & \makebox[48pt][l]{\makebox[22pt][r]{\textit{52.4}}\textsubscript{\,\scriptsize \textcolor[HTML]{287A54}{+13.5}}} & \makebox[48pt][l]{\makebox[22pt][r]{58.8}\textsubscript{\,\scriptsize \textcolor[HTML]{287A54}{+5.3}}} & \makebox[48pt][l]{\makebox[22pt][r]{30.6}\textsubscript{\,\scriptsize \textcolor[HTML]{287A54}{+7.1}}} & \makebox[48pt][l]{\makebox[22pt][r]{\textit{51.0}}\textsubscript{\,\scriptsize \textcolor[HTML]{287A54}{+8.8}}} \\
 & Self-Reflection & \makebox[48pt][l]{\makebox[22pt][r]{57.1}\textsubscript{\,\scriptsize \textcolor[HTML]{287A54}{+4.1}}} & \makebox[48pt][l]{\makebox[22pt][r]{41.8}\textsubscript{\,\scriptsize \textcolor[HTML]{287A54}{+2.9}}} & \makebox[48pt][l]{\makebox[22pt][r]{57.6}\textsubscript{\,\scriptsize \textcolor[HTML]{287A54}{+4.1}}} & \makebox[48pt][l]{\makebox[22pt][r]{\textit{32.9}}\textsubscript{\,\scriptsize \textcolor[HTML]{287A54}{+9.4}}} & \makebox[48pt][l]{\makebox[22pt][r]{47.4}\textsubscript{\,\scriptsize \textcolor[HTML]{287A54}{+5.1}}} \\
 & CheckList & \makebox[48pt][l]{\makebox[22pt][r]{56.5}\textsubscript{\,\scriptsize \textcolor[HTML]{287A54}{+3.5}}} & \makebox[48pt][l]{\makebox[22pt][r]{41.2}\textsubscript{\,\scriptsize \textcolor[HTML]{287A54}{+2.4}}} & \makebox[48pt][l]{\makebox[22pt][r]{58.2}\textsubscript{\,\scriptsize \textcolor[HTML]{287A54}{+4.7}}} & \makebox[48pt][l]{\makebox[22pt][r]{30.0}\textsubscript{\,\scriptsize \textcolor[HTML]{287A54}{+6.5}}} & \makebox[48pt][l]{\makebox[22pt][r]{46.5}\textsubscript{\,\scriptsize \textcolor[HTML]{287A54}{+4.3}}} \\
 & ProgCo & \makebox[48pt][l]{\makebox[22pt][r]{58.8}\textsubscript{\,\scriptsize \textcolor[HTML]{287A54}{+5.9}}} & \makebox[48pt][l]{\makebox[22pt][r]{41.8}\textsubscript{\,\scriptsize \textcolor[HTML]{287A54}{+2.9}}} & \makebox[48pt][l]{\makebox[22pt][r]{57.1}\textsubscript{\,\scriptsize \textcolor[HTML]{287A54}{+3.5}}} & \makebox[48pt][l]{\makebox[22pt][r]{24.7}\textsubscript{\,\scriptsize \textcolor[HTML]{287A54}{+1.2}}} & \makebox[48pt][l]{\makebox[22pt][r]{45.6}\textsubscript{\,\scriptsize \textcolor[HTML]{287A54}{+3.4}}} \\
 & ProgCo-Py & \makebox[48pt][l]{\makebox[22pt][r]{\textit{63.5}}\textsubscript{\,\scriptsize \textcolor[HTML]{287A54}{+10.6}}} & \makebox[48pt][l]{\makebox[22pt][r]{48.8}\textsubscript{\,\scriptsize \textcolor[HTML]{287A54}{+10.0}}} & \makebox[48pt][l]{\makebox[22pt][r]{\textit{60.6}}\textsubscript{\,\scriptsize \textcolor[HTML]{287A54}{+7.1}}} & \makebox[48pt][l]{\makebox[22pt][r]{26.5}\textsubscript{\,\scriptsize \textcolor[HTML]{287A54}{+2.9}}} & \makebox[48pt][l]{\makebox[22pt][r]{49.9}\textsubscript{\,\scriptsize \textcolor[HTML]{287A54}{+7.6}}} \\
 & Self-Consistency & \makebox[48pt][l]{\makebox[22pt][r]{60.0}\textsubscript{\,\scriptsize \textcolor[HTML]{287A54}{+7.1}}} & \makebox[48pt][l]{\makebox[22pt][r]{41.2}\textsubscript{\,\scriptsize \textcolor[HTML]{287A54}{+2.4}}} & \makebox[48pt][l]{\makebox[22pt][r]{60.0}\textsubscript{\,\scriptsize \textcolor[HTML]{287A54}{+6.5}}} & \makebox[48pt][l]{\makebox[22pt][r]{25.9}\textsubscript{\,\scriptsize \textcolor[HTML]{287A54}{+2.4}}} & \makebox[48pt][l]{\makebox[22pt][r]{46.8}\textsubscript{\,\scriptsize \textcolor[HTML]{287A54}{+4.6}}} \\
\cmidrule(l){2-7}
 & SC2SE\textsubscript{corr} (Ours) & \makebox[48pt][l]{\makebox[22pt][r]{\textbf{72.9}}\textsubscript{\,\scriptsize \textcolor[HTML]{287A54}{+20.0}}} & \makebox[48pt][l]{\makebox[22pt][r]{\textbf{65.3}}\textsubscript{\,\scriptsize \textcolor[HTML]{287A54}{+26.5}}} & \makebox[48pt][l]{\makebox[22pt][r]{\textbf{63.5}}\textsubscript{\,\scriptsize \textcolor[HTML]{287A54}{+10.0}}} & \makebox[48pt][l]{\makebox[22pt][r]{\textbf{47.1}}\textsubscript{\,\scriptsize \textcolor[HTML]{287A54}{+23.5}}} & \makebox[48pt][l]{\makebox[22pt][r]{\textbf{62.2}}\textsubscript{\,\scriptsize \textcolor[HTML]{287A54}{+20.0}}} \\
\bottomrule\end{tabular*}\endgroup
\par\vspace{3pt}{\raggedright\footnotesize Base gives the accuracy of the shared initial answers. SC2SE\textsubscript{init} uses the learned skills before correction on the current problem. SC2SE\textsubscript{corr} is the final answer after correction. Subscripts give the percentage-point change from Base. Bold and italic mark the highest and second-highest accuracy within each group, including ties.\par}
\par}
\smallskip
\includegraphics[width=\linewidth,trim=0 2.5bp 0 4bp,clip]{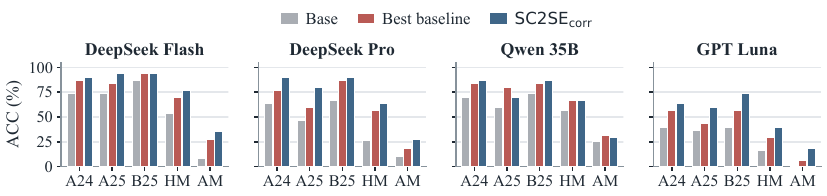}
\caption{Per-dataset ACC for shared initial answers (Base), the best baseline, and $\mathrm{SC2SE}_{\mathrm{corr}}$. The best baseline has the highest ACC among compared baselines for the same model and dataset.}
\label{fig:s5-main-dataset-gains}
\end{figure}

$\mathrm{SC2SE}_{\mathrm{corr}}$ outperforms all listed baselines on all four models (Table~\ref{tab:s5-main-four-models}). Mean ACC reaches \MainCorrectedMean\%, \MainBaselineGain{} percentage points above Self-Refine (\MainBaselineMean\%), the highest-mean-ACC baseline. Gains span models with different base capabilities: DeepSeek Pro's 12.9-percentage-point gain over its best baseline indicates benefits even with weaker shared initial answers.

At the dataset level, Figure~\ref{fig:s5-main-dataset-gains} shows that SC2SE exceeds the corresponding best baseline in 16 of the 20 model--dataset combinations and ties it in two. On Qwen 35B, the best baseline achieves higher accuracy on A25 and AM.

Without ground-truth answers as learning feedback, skill-assisted initial answers ($\mathrm{SC2SE}_{\mathrm{init}}$) reach \MainInitialMean\% mean ACC, above the averages for Dynamic Cheatsheet and ACE. Further correction adds \MainCorrectionGain{} percentage points. This indicates complementary roles for experience reuse and current-answer revision: accumulated skills improve initial answers, while verification and revision address their remaining problems.

SC2SE converts stepwise verification and revision evidence into problem-solving skills. Its initial-answer advantage may relate to this organization: after distillation and role calibration, diagnostic information may be easier for the model to use in subsequent solving. Dynamic Cheatsheet and ACE likewise note that experience reliability and models' ability to use it affect gains, while incorrect memories or low-quality reflections can introduce noise~\cite{suzgun2026dynamic,zhang2026ace}.

\subsection{Ablation Study}
\label{sec:s5-component-analysis}
\begin{wraptable}[10]{r}{0.55\textwidth}
\centering
\begingroup
\caption{Skill-component comparison. ACC (\%).}
\label{tab:s5-components}
\small
\setlength{\tabcolsep}{2pt}
\renewcommand{\arraystretch}{1.0}
\begin{tabular}{@{}l@{\hspace{6pt}}cccc@{}}
\toprule
Method & Flash & Pro & Qwen 35B & Luna \\
\midrule
Base & 52.9 & 38.8 & 53.5 & 23.5 \\
$\mathrm{SC2SE}_{\mathrm{init}}$ & \textbf{58.8} & \textbf{44.1} & \textbf{55.9} & \textbf{25.9} \\
\midrule
SC2SE (w/o Skills) & 70.0 & 61.2 & 64.1 & 51.8 \\
$\mathrm{SC2SE}_{\mathrm{corr}}$ & \textbf{72.9} & \textbf{65.3} & 63.5 & 47.1 \\
\bottomrule
\end{tabular}
\endgroup
\end{wraptable}

Table~\ref{tab:s5-components} uses an independently implemented \mbox{SC2SE (w/o Skills)} as a no-skill reference to compare the effects of skills on initial answers and corrected results separately.
On all four models, skill-assisted initial answers ($\mathrm{SC2SE}_{\mathrm{init}}$) outperform the shared initial answers (Base). After further correction, the full method ($\mathrm{SC2SE}_{\mathrm{corr}}$) outperforms the no-skill reference on Flash and Pro. The no-skill reference has higher accuracy on Qwen 35B and GPT Luna. Across the four models, skills helped more on the initial answer.

\subsection{Skill Evolution and Experience Reuse}
\label{sec:s5-learning-analysis}
\label{sec:s5-skill-scale}
\label{sec:s5-paired-analysis}
\label{sec:s5-evidence-cases}

\begin{figure}[!tb]
\centering
\begin{minipage}[t]{.49\linewidth}\vspace{0pt}
\centering
\includegraphics[width=\linewidth,trim=0 1bp 0 4.5bp,clip]{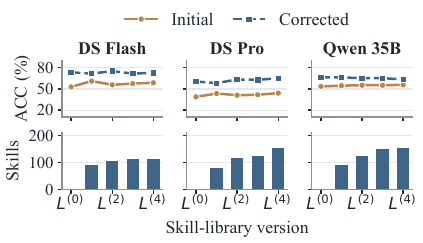}
\caption{Skill-library evolution across three models: skill-assisted initial and corrected ACC on 170 problems per model at each library version (top), and skill counts (bottom). Per-dataset growth and update counts: Appendix~\ref{app:s5-skills}.}
\label{fig:s5-learning-curves}
\label{fig:s5-skill-total}
\end{minipage}\hfill
\begin{minipage}[t]{.49\linewidth}\vspace{0pt}
\centering
\includegraphics[width=\linewidth,trim=0 2.5bp 0 1bp,clip]{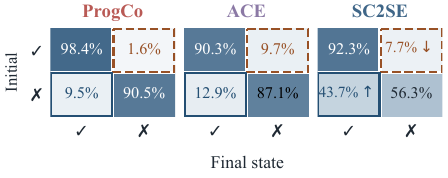}
\caption{Transitions from shared initial answers (rows) to method outputs (columns); $\checkmark$/$\times$ denotes correct/incorrect. Each row is normalized to 100\%. Blue/dashed orange outlines mark repair/regression rates; arrows indicate desired directions. All four models: Appendix Table~\ref{tab:s5-method-transitions}.}
\label{fig:s5-true-transitions}
\end{minipage}
\end{figure}

Further correction improves skill-assisted initial-answer ACC at every library version for all three models (Figure~\ref{fig:s5-learning-curves}). For Flash, rapid early library construction gives way to fewer additions, while skills continue supporting answering. Library size and ACC change at different rates, suggesting that skill-accumulation evaluation also requires attention to guidance content and actual use.

The following case illustrates correction experience becoming skills for subsequent initial answers.

\begin{paperprompt}[breakable=false,top=4pt,bottom=4pt,before skip=4pt,after skip=4pt]
\small
\setlength{\parindent}{0pt}
\setlength{\parskip}{3pt}
\textbf{Example: From Correction to Skill Reuse}

\textbf{Problem.} After establishing $p=17$, find the smallest positive integer $m$ such that $m^4+1$ is divisible by $289$. The initial answer, 134, is feasible but misses a smaller solution. Correction feedback identifies incomplete candidate-root enumeration, and the revised answer is 110.

\textbf{From error to skill.} This problem contributes to batch-level reflection, producing guidance to enumerate all roots modulo a prime before lifting them to higher prime-power moduli. The resulting skill passes the role check and is retained in $L^{(1)}$.

\textbf{Skill reuse.} With $L^{(1)}$, the model answers the problem again, completes the candidate enumeration and checks, and produces the correct initial answer, 110, before subsequent correction.
\end{paperprompt}

This case reuses the full library on the same problem, showing how error diagnoses become actionable checks in a subsequent initial answer. The complete case and role-calibration records appear in Appendix~\ref{app:s5-role-verification}.

\subsection{Error Repair and Correct-Answer Preservation}
\label{sec:s5-true-transitions}

To compare how often SC2SE repairs errors and preserves correct answers, we use ProgCo to represent programmatic correction and ACE to represent experience accumulation. Among the five baselines in the experience and process guidance group, ACE had the highest mean accuracy (Table~\ref{tab:s5-main-four-models}). Pairing each method's final outputs with the same shared initial answers (Base) separates error repair from correct-answer preservation. Figure~\ref{fig:s5-true-transitions} pools per-problem paired results for Flash, Pro, and Qwen 35B.

SC2SE repairs 43.7\% of shared-initial-answer errors while limiting regressions on initially correct answers to 7.7\% (Figure~\ref{fig:s5-true-transitions}). Its repair rate exceeds both comparators', while its regression rate is below ACE's. Accounting for initial correct/incorrect group sizes, repair gains substantially outweigh regression losses, indicating that overall improvement primarily comes from recovering previously failed problems. This links overall ACC gains to per-problem repairs and regressions; Appendix Table~\ref{tab:s5-update-audit} reports within-method changes across the two stages.

\par\begingroup\noindent\ignorespaces
The appendix reports skill transfer to unseen problems (Appendix~\ref{app:s5-transfer}), comparisons of skill accumulation methods, the role calibration ablation, and confidence intervals (Tables~\ref{tab:sc-evolib} through~\ref{tab:sc-skill-ci}), Qwen's results by round (Table~\ref{tab:sc-qwen}), and the computational budget analysis (Appendix~\ref{app:s5-cost}).
\par\endgroup

\section{Conclusion}

SC2SE transforms stepwise mathematical correction experience into reusable skills through agent collaboration, experience distillation, and role calibration. With frozen model parameters, SC2SE updates its external skill library in a test-time learning cycle (correction $\rightarrow$ skill accumulation $\rightarrow$ skill-assisted answering $\rightarrow$ further correction). These experiments show that learned skills improve initial-answer accuracy on average and that SC2SE achieves the highest mean accuracy after correction. Correcting the current answer can also yield skills for later attempts. Future work will explore SC2SE in domains such as program reasoning and scientific problem solving, and investigate skill transfer and continual adaptation across tasks and environments.

\subsection*{Statement on AI Use}

This research was led by the authors. Generative AI was used to support discussions of research design, implementation and analysis, and manuscript translation and editing. The authors are responsible for the research content and conclusions.

\subsection*{Reproducibility Statement}

Code is available at \url{https://github.com/TicusFFF/SC2SE}. Supporting experimental records will be released following publication acceptance. Experimental settings and supporting analyses are detailed in Appendices~\ref{app:s5-main-details}--\ref{app:s5-role-verification}.

\FloatBarrier
\bibliographystyle{iclr2027_conference}
\bibliography{references}

\clearpage
\appendix
\raggedbottom
\setlength{\textfloatsep}{20pt plus 2pt minus 4pt}
\setlength{\intextsep}{12pt plus 2pt minus 2pt}
\setlength{\abovecaptionskip}{10pt}
\section*{Appendix: Supporting Evidence and Reproducibility Materials}
\noindent Appendix A presents the pseudocode; B provides complete per-dataset results, paired method comparisons, and cross-dataset transfer; C describes the data and configurations; D describes how the skill library changes across updates; E reports costs; and F presents cases and prompts.
\section{SC2SE Pseudocode}
\label{app:s5-algorithm}

\begin{algorithm}[H]
\caption{SC2SE: skill learning and final-library evaluation}
\label{alg:s5-complete}
\begingroup
\small
\algrenewcommand\algorithmicindent{1em}
\algrenewcommand\algorithmiccomment[1]{\hfill$\triangleright$~\textit{#1}}
\begin{algorithmic}[1]
\Require Problem pool $\mathcal P$; update rounds $T$; edit limits $\{b_i\}$; correction budget; optional shared initial answers
\Ensure Final library $L^{(T)}$ and paired initial and corrected outputs
\Statex Run per model--dataset pair with frozen model parameters.
\State $L^{(0)}\gets\varnothing$; initialize role-approval and library-evaluation caches
\State Solve $\mathcal P$ with $L^{(0)}$, verify once, and cache the results
\For{$i=0,\ldots,T-1$}
    \Statex \textbf{Stage 1: correction and experience acquisition}
    \For{each $x\in\mathcal P$}
        \State Set $(y_0,a_0)$ to the shared answer if $i=0$ and available, or to $\mathcal A_{\mathrm{sol}}(x;L^{(i)})$
        \State $\tau_x^{(i)}\gets\mathcal A_{\mathrm{cor}}^{\mathrm{corr}}(x,y_0,a_0)$ \Comment{stop: pass, exhausted budget, or execution error}
        \Statex \hspace{\algorithmicindent}\hspace{\algorithmicindent}Check claims in order with tools as needed; revise using feedback at the first inconsistency.
        \Statex \hspace{\algorithmicindent}\hspace{\algorithmicindent}Rebuild the plan if $a$ changes; otherwise refine it. Retain the latest solution at termination.
    \EndFor
    \State Extract $D^{(i)}$ from trajectories without verification execution errors
    \State Fix labels by each initial answer's first self-verification; raise an error if $D^{(i)}=\varnothing$
    \Statex \textbf{Stage 2: skill evolution}
    \State $E\gets\mathcal A_{\mathrm{evo}}^{\mathrm{reflect}}(D^{(i)};L^{(i)})$ \Comment{separate success/failure minibatches}
    \Statex \hspace{\algorithmicindent}Compress supporting solutions at the context threshold; preserve key evidence verbatim.
    \State $E_{\mathrm{ref}}^{(i)}\gets\mathcal A_{\mathrm{cal}}(E;L^{(i)})$ \Comment{itemwise solver-role checks}
    \Statex \hspace{\algorithmicindent}Reuse matching approvals; repair/recheck unsuitable skills, preserving mathematical content.
    \Statex \hspace{\algorithmicindent}Drop failed skills and empty add/replace proposals; structurally check deletions.
    \State \textbf{if} $E_{\mathrm{ref}}^{(i)}=\varnothing$ \textbf{then} save $L^{(i+1)}\gets L^{(i)}$ and continue
    \State $E_{\mathrm{merge}}^{(i)}\gets\mathcal A_{\mathrm{cal}}\!\left(\mathcal A_{\mathrm{evo}}^{\mathrm{merge}}(E_{\mathrm{ref}}^{(i)};L^{(i)});L^{(i)}\right)$ \Comment{same checks after aggregation}
    \Statex \hspace{\algorithmicindent}On technical errors in either calibration call, save $L^{(i+1)}\gets L^{(i)}$ and continue.
    \State $E_{\mathrm{sel}}^{(i)}\gets\mathcal A_{\mathrm{evo}}^{\mathrm{rank}}(E_{\mathrm{merge}}^{(i)};L^{(i)},b_i)$ \Comment{at most $b_i$ proposals}
    \Statex \hspace{\algorithmicindent}Keep all if within the limit; use input order if ranking retries fail.
    \State $L^{(i)\prime}\gets\operatorname{Apply}(L^{(i)},E_{\mathrm{sel}}^{(i)})$ \Comment{validate edit types and targets}
    \Statex \hspace{\algorithmicindent}Keep the current library if no edit applies.
    \Statex \textbf{Stage 3: skill application}
    \If{$L^{(i)\prime}$ has no cached evaluation}
        \For{each $x\in\mathcal P$}
            \State $(y_0,a_0)\gets\mathcal A_{\mathrm{sol}}(x;L^{(i)\prime})$; record $\mathcal A_{\mathrm{cor}}^{\mathrm{ver}}(x,y_0,a_0)$ \Comment{verify once; no revision}
        \EndFor
        \State Cache the results
    \EndIf
    \State $L^{(i+1)}\gets L^{(i)\prime}$; save the library and round records \Comment{accept the valid candidate}
\EndFor
\Statex \textbf{Final-library evaluation}
\State Fix $L^{(T)}$
\For{each $x\in\mathcal P$}
    \State $(y_{\mathrm{init}},a_{\mathrm{init}})\gets\mathcal A_{\mathrm{sol}}(x;L^{(T)})$
    \State $(y_{\mathrm{corr}},a_{\mathrm{corr}})\gets\operatorname{Final}\!\left(\mathcal A_{\mathrm{cor}}^{\mathrm{corr}}(x,y_{\mathrm{init}},a_{\mathrm{init}})\right)$ \Comment{same correction procedure}
    \State Save both outputs \Comment{identical if unrevised}
\EndFor
\State \Return $L^{(T)}$ and all paired outputs
\end{algorithmic}
\endgroup
\end{algorithm}
\clearpage

\section{Per-Dataset Results and Paired Method Comparisons}\label{app:s5-main-details}
Tables~\ref{tab:s5-main-detail-flash}--\ref{tab:s5-main-detail-luna} give per-dataset accuracy for every method in Table~\ref{tab:s5-main-four-models}. Each model is evaluated on 170 problems. Avg is weighted by problem count, and its colored subscript indicates the ACC change relative to that model's Base, in percentage points. Boldface marks the best value among the baselines and full SC2SE results, including ties.
\begin{table}[H]\centering\small
\caption{DeepSeek-V4.1-Flash: per-dataset ACC (\%).}
\label{tab:s5-main-detail-flash}
\setlength{\tabcolsep}{3pt}\renewcommand{\arraystretch}{1.06}
\begin{tabular*}{\linewidth}{@{\extracolsep{\fill}}clrrrrrr@{}}\toprule
Group & Method & A24 & A25 & B25 & HM & AM & Avg \\
\midrule
Baseline & Base & 73.3 & 73.3 & 86.7 & 53.3 & 8.0 & \(52.9_{\,\makebox[19pt][l]{}}\) \\
\midrule
\multirow{6}{*}{\footnotesize\shortstack{Experience\\and process\\guidance}} & Dynamic Cheatsheet & 76.7 & 83.3 & 80.0 & 66.7 & 6.0 & \(55.9_{\,\makebox[19pt][l]{\scriptsize\textcolor[HTML]{287A54}{+2.9}}}\) \\
 & ACE & 76.7 & 76.7 & 86.7 & 53.3 & 8.0 & \(54.1_{\,\makebox[19pt][l]{\scriptsize\textcolor[HTML]{287A54}{+1.2}}}\) \\
 & TrigReason & 73.3 & 70.0 & 86.7 & 60.0 & 10.0 & \(54.1_{\,\makebox[19pt][l]{\scriptsize\textcolor[HTML]{287A54}{+1.2}}}\) \\
 & SpecReason & 86.7 & 73.3 & 80.0 & 53.3 & 16.0 & \(56.5_{\,\makebox[19pt][l]{\scriptsize\textcolor[HTML]{287A54}{+3.5}}}\) \\
 & ConciseHint & 86.7 & 76.7 & 86.7 & 50.0 & 8.0 & \(55.3_{\,\makebox[19pt][l]{\scriptsize\textcolor[HTML]{287A54}{+2.4}}}\) \\
\cmidrule(l){2-8}
 & $\mathrm{SC2SE}_{\mathrm{init}}$ & 83.3 & 76.7 & 90.0 & 60.0 & 14.0 & \(58.8_{\,\makebox[19pt][l]{\scriptsize\textcolor[HTML]{287A54}{+5.9}}}\) \\
\midrule
\multirow{8}{*}{\footnotesize\shortstack{Answer\\revision and\\selection}} & Reflex & 83.3 & 83.3 & 90.0 & 60.0 & 16.0 & \(60.6_{\,\makebox[19pt][l]{\scriptsize\textcolor[HTML]{287A54}{+7.6}}}\) \\
 & Self-Refine & 86.7 & 83.3 & 83.3 & 70.0 & 18.0 & \(62.4_{\,\makebox[19pt][l]{\scriptsize\textcolor[HTML]{287A54}{+9.4}}}\) \\
 & Self-Reflection & 80.0 & 73.3 & \textbf{93.3} & 63.3 & 8.0 & \(57.1_{\,\makebox[19pt][l]{\scriptsize\textcolor[HTML]{287A54}{+4.1}}}\) \\
 & CheckList & 76.7 & 76.7 & 86.7 & 60.0 & 12.0 & \(56.5_{\,\makebox[19pt][l]{\scriptsize\textcolor[HTML]{287A54}{+3.5}}}\) \\
 & ProgCo & 86.7 & 73.3 & 86.7 & 63.3 & 14.0 & \(58.8_{\,\makebox[19pt][l]{\scriptsize\textcolor[HTML]{287A54}{+5.9}}}\) \\
 & ProgCo-Py & 83.3 & 76.7 & 90.0 & 63.3 & 28.0 & \(63.5_{\,\makebox[19pt][l]{\scriptsize\textcolor[HTML]{287A54}{+10.6}}}\) \\
 & Self-Consistency & 86.7 & 83.3 & 83.3 & 60.0 & 16.0 & \(60.0_{\,\makebox[19pt][l]{\scriptsize\textcolor[HTML]{287A54}{+7.1}}}\) \\
\cmidrule(l){2-8}
 & $\mathrm{SC2SE}_{\mathrm{corr}}$ & \textbf{90.0} & \textbf{93.3} & \textbf{93.3} & \textbf{76.7} & \textbf{36.0} & \(\mathbf{72.9}_{\,\makebox[19pt][l]{\scriptsize\textcolor[HTML]{287A54}{+20.0}}}\) \\
\bottomrule\end{tabular*}\end{table}
\begin{table}[H]\centering\small
\caption{DeepSeek-V4-Pro: per-dataset ACC (\%).}
\label{tab:s5-main-detail-pro}
\setlength{\tabcolsep}{3pt}\renewcommand{\arraystretch}{1.06}
\begin{tabular*}{\linewidth}{@{\extracolsep{\fill}}clrrrrrr@{}}\toprule
Group & Method & A24 & A25 & B25 & HM & AM & Avg \\
\midrule
Baseline & Base & 63.3 & 46.7 & 66.7 & 26.7 & 10.0 & \(38.8_{\,\makebox[19pt][l]{}}\) \\
\midrule
\multirow{6}{*}{\footnotesize\shortstack{Experience\\and process\\guidance}} & Dynamic Cheatsheet & 66.7 & 60.0 & 73.3 & 36.7 & 10.0 & \(44.7_{\,\makebox[19pt][l]{\scriptsize\textcolor[HTML]{287A54}{+5.9}}}\) \\
 & ACE & 63.3 & 50.0 & 73.3 & 36.7 & 18.0 & \(44.7_{\,\makebox[19pt][l]{\scriptsize\textcolor[HTML]{287A54}{+5.9}}}\) \\
 & TrigReason & 56.7 & 36.7 & 60.0 & 33.3 & 14.0 & \(37.1_{\,\makebox[19pt][l]{\scriptsize\textcolor[HTML]{B64242}{-1.8}}}\) \\
 & SpecReason & 60.0 & 50.0 & 66.7 & 30.0 & 4.0 & \(37.6_{\,\makebox[19pt][l]{\scriptsize\textcolor[HTML]{B64242}{-1.2}}}\) \\
 & ConciseHint & 60.0 & 36.7 & 63.3 & 23.3 & 8.0 & \(34.7_{\,\makebox[19pt][l]{\scriptsize\textcolor[HTML]{B64242}{-4.1}}}\) \\
\cmidrule(l){2-8}
 & $\mathrm{SC2SE}_{\mathrm{init}}$ & 66.7 & 50.0 & 66.7 & 43.3 & 14.0 & \(44.1_{\,\makebox[19pt][l]{\scriptsize\textcolor[HTML]{287A54}{+5.3}}}\) \\
\midrule
\multirow{8}{*}{\footnotesize\shortstack{Answer\\revision and\\selection}} & Reflex & 63.3 & 43.3 & 66.7 & 30.0 & 10.0 & \(38.8_{\,\makebox[19pt][l]{\scriptsize\textcolor[HTML]{697985}{0.0}}}\) \\
 & Self-Refine & 70.0 & 60.0 & 86.7 & 56.7 & 14.0 & \(52.4_{\,\makebox[19pt][l]{\scriptsize\textcolor[HTML]{287A54}{+13.5}}}\) \\
 & Self-Reflection & 76.7 & 46.7 & 66.7 & 30.0 & 10.0 & \(41.8_{\,\makebox[19pt][l]{\scriptsize\textcolor[HTML]{287A54}{+2.9}}}\) \\
 & CheckList & 66.7 & 46.7 & 66.7 & 33.3 & 12.0 & \(41.2_{\,\makebox[19pt][l]{\scriptsize\textcolor[HTML]{287A54}{+2.4}}}\) \\
 & ProgCo & 70.0 & 50.0 & 70.0 & 30.0 & 10.0 & \(41.8_{\,\makebox[19pt][l]{\scriptsize\textcolor[HTML]{287A54}{+2.9}}}\) \\
 & ProgCo-Py & 70.0 & 56.7 & 83.3 & 43.3 & 14.0 & \(48.8_{\,\makebox[19pt][l]{\scriptsize\textcolor[HTML]{287A54}{+10.0}}}\) \\
 & Self-Consistency & 60.0 & 50.0 & 73.3 & 36.7 & 8.0 & \(41.2_{\,\makebox[19pt][l]{\scriptsize\textcolor[HTML]{287A54}{+2.4}}}\) \\
\cmidrule(l){2-8}
 & $\mathrm{SC2SE}_{\mathrm{corr}}$ & \textbf{90.0} & \textbf{80.0} & \textbf{90.0} & \textbf{63.3} & \textbf{28.0} & \(\mathbf{65.3}_{\,\makebox[19pt][l]{\scriptsize\textcolor[HTML]{287A54}{+26.5}}}\) \\
\bottomrule\end{tabular*}\end{table}
\begin{table}[H]\centering\small
\caption{Qwen3.6-35B-A3B: per-dataset ACC (\%).}
\label{tab:s5-main-detail-qwen35}
\setlength{\tabcolsep}{3pt}\renewcommand{\arraystretch}{1.06}
\begin{tabular*}{\linewidth}{@{\extracolsep{\fill}}clrrrrrr@{}}\toprule
Group & Method & A24 & A25 & B25 & HM & AM & Avg \\
\midrule
Baseline & Base & 70.0 & 60.0 & 73.3 & 56.7 & 26.0 & \(53.5_{\,\makebox[19pt][l]{}}\) \\
\midrule
\multirow{6}{*}{\footnotesize\shortstack{Experience\\and process\\guidance}} & Dynamic Cheatsheet & 73.3 & 66.7 & 76.7 & 43.3 & 18.0 & \(51.2_{\,\makebox[19pt][l]{\scriptsize\textcolor[HTML]{B64242}{-2.4}}}\) \\
 & ACE & 73.3 & 70.0 & 66.7 & 53.3 & 20.0 & \(52.4_{\,\makebox[19pt][l]{\scriptsize\textcolor[HTML]{B64242}{-1.2}}}\) \\
 & TrigReason & 73.3 & 73.3 & 73.3 & \textbf{66.7} & 10.0 & \(53.5_{\,\makebox[19pt][l]{\scriptsize\textcolor[HTML]{697985}{0.0}}}\) \\
 & SpecReason & 80.0 & 53.3 & 70.0 & 60.0 & 14.0 & \(50.6_{\,\makebox[19pt][l]{\scriptsize\textcolor[HTML]{B64242}{-2.9}}}\) \\
 & ConciseHint & 63.3 & 53.3 & 66.7 & 43.3 & 12.0 & \(43.5_{\,\makebox[19pt][l]{\scriptsize\textcolor[HTML]{B64242}{-10.0}}}\) \\
\cmidrule(l){2-8}
 & $\mathrm{SC2SE}_{\mathrm{init}}$ & 86.7 & 53.3 & 86.7 & 56.7 & 20.0 & \(55.9_{\,\makebox[19pt][l]{\scriptsize\textcolor[HTML]{287A54}{+2.4}}}\) \\
\midrule
\multirow{8}{*}{\footnotesize\shortstack{Answer\\revision and\\selection}} & Reflex & 70.0 & 60.0 & 76.7 & \textbf{66.7} & 28.0 & \(56.5_{\,\makebox[19pt][l]{\scriptsize\textcolor[HTML]{287A54}{+2.9}}}\) \\
 & Self-Refine & 80.0 & 66.7 & 76.7 & 63.3 & 28.0 & \(58.8_{\,\makebox[19pt][l]{\scriptsize\textcolor[HTML]{287A54}{+5.3}}}\) \\
 & Self-Reflection & 70.0 & 60.0 & 80.0 & 63.3 & \textbf{32.0} & \(57.6_{\,\makebox[19pt][l]{\scriptsize\textcolor[HTML]{287A54}{+4.1}}}\) \\
 & CheckList & 80.0 & 63.3 & 73.3 & 63.3 & 30.0 & \(58.2_{\,\makebox[19pt][l]{\scriptsize\textcolor[HTML]{287A54}{+4.7}}}\) \\
 & ProgCo & 76.7 & 66.7 & 73.3 & 60.0 & 28.0 & \(57.1_{\,\makebox[19pt][l]{\scriptsize\textcolor[HTML]{287A54}{+3.5}}}\) \\
 & ProgCo-Py & 76.7 & 73.3 & 80.0 & 60.0 & \textbf{32.0} & \(60.6_{\,\makebox[19pt][l]{\scriptsize\textcolor[HTML]{287A54}{+7.1}}}\) \\
 & Self-Consistency & 83.3 & \textbf{80.0} & 83.3 & \textbf{66.7} & 16.0 & \(60.0_{\,\makebox[19pt][l]{\scriptsize\textcolor[HTML]{287A54}{+6.5}}}\) \\
\cmidrule(l){2-8}
 & $\mathrm{SC2SE}_{\mathrm{corr}}$ & \textbf{86.7} & 70.0 & \textbf{86.7} & \textbf{66.7} & 30.0 & \(\mathbf{63.5}_{\,\makebox[19pt][l]{\scriptsize\textcolor[HTML]{287A54}{+10.0}}}\) \\
\bottomrule\end{tabular*}\end{table}
\begin{table}[H]\centering\small
\caption{GPT-5.6-Luna: per-dataset ACC (\%).}
\label{tab:s5-main-detail-luna}
\setlength{\tabcolsep}{3pt}\renewcommand{\arraystretch}{1.06}
\begin{tabular*}{\linewidth}{@{\extracolsep{\fill}}clrrrrrr@{}}\toprule
Group & Method & A24 & A25 & B25 & HM & AM & Avg \\
\midrule
Baseline & Base & 40.0 & 36.7 & 40.0 & 16.7 & 0.0 & \(23.5_{\,\makebox[19pt][l]{}}\) \\
\midrule
\multirow{6}{*}{\footnotesize\shortstack{Experience\\and process\\guidance}} & Dynamic Cheatsheet & 33.3 & 13.3 & 33.3 & 10.0 & 0.0 & \(15.9_{\,\makebox[19pt][l]{\scriptsize\textcolor[HTML]{B64242}{-7.6}}}\) \\
 & ACE & 33.3 & 40.0 & 40.0 & 13.3 & 0.0 & \(22.4_{\,\makebox[19pt][l]{\scriptsize\textcolor[HTML]{B64242}{-1.2}}}\) \\
 & TrigReason & 40.0 & 40.0 & 30.0 & 20.0 & 4.0 & \(24.1_{\,\makebox[19pt][l]{\scriptsize\textcolor[HTML]{287A54}{+0.6}}}\) \\
 & SpecReason & 36.7 & 30.0 & 43.3 & 13.3 & 2.0 & \(22.4_{\,\makebox[19pt][l]{\scriptsize\textcolor[HTML]{B64242}{-1.2}}}\) \\
 & ConciseHint & 30.0 & 23.3 & 26.7 & 13.3 & 0.0 & \(16.5_{\,\makebox[19pt][l]{\scriptsize\textcolor[HTML]{B64242}{-7.1}}}\) \\
\cmidrule(l){2-8}
 & $\mathrm{SC2SE}_{\mathrm{init}}$ & 33.3 & 50.0 & 40.0 & 16.7 & 4.0 & \(25.9_{\,\makebox[19pt][l]{\scriptsize\textcolor[HTML]{287A54}{+2.4}}}\) \\
\midrule
\multirow{8}{*}{\footnotesize\shortstack{Answer\\revision and\\selection}} & Reflex & 56.7 & 40.0 & 56.7 & 23.3 & 2.0 & \(31.8_{\,\makebox[19pt][l]{\scriptsize\textcolor[HTML]{287A54}{+8.2}}}\) \\
 & Self-Refine & 53.3 & 43.3 & 46.7 & 23.3 & 4.0 & \(30.6_{\,\makebox[19pt][l]{\scriptsize\textcolor[HTML]{287A54}{+7.1}}}\) \\
 & Self-Reflection & 56.7 & 40.0 & 53.3 & 30.0 & 4.0 & \(32.9_{\,\makebox[19pt][l]{\scriptsize\textcolor[HTML]{287A54}{+9.4}}}\) \\
 & CheckList & 53.3 & 40.0 & 43.3 & 23.3 & 6.0 & \(30.0_{\,\makebox[19pt][l]{\scriptsize\textcolor[HTML]{287A54}{+6.5}}}\) \\
 & ProgCo & 50.0 & 36.7 & 40.0 & 13.3 & 0.0 & \(24.7_{\,\makebox[19pt][l]{\scriptsize\textcolor[HTML]{287A54}{+1.2}}}\) \\
 & ProgCo-Py & 40.0 & 40.0 & 43.3 & 23.3 & 2.0 & \(26.5_{\,\makebox[19pt][l]{\scriptsize\textcolor[HTML]{287A54}{+2.9}}}\) \\
 & Self-Consistency & 46.7 & 36.7 & 43.3 & 20.0 & 0.0 & \(25.9_{\,\makebox[19pt][l]{\scriptsize\textcolor[HTML]{287A54}{+2.4}}}\) \\
\cmidrule(l){2-8}
 & $\mathrm{SC2SE}_{\mathrm{corr}}$ & \textbf{63.3} & \textbf{60.0} & \textbf{73.3} & \textbf{40.0} & \textbf{18.0} & \(\mathbf{47.1}_{\,\makebox[19pt][l]{\scriptsize\textcolor[HTML]{287A54}{+23.5}}}\) \\
\bottomrule\end{tabular*}\end{table}
\FloatBarrier

\subsection{Per-Model Transition Rates for Method Comparisons}
Table~\ref{tab:s5-method-transitions} provides results for all four models corresponding to Figure~\ref{fig:s5-true-transitions}; SC2SE uses the corrected outputs from the final skill library.

\begin{table}[!htbp]\centering\small
\caption{Per-model conditional transition rates (\%) from paired method comparisons. $\checkmark$/$\times$ denotes correct/incorrect. The first two columns use initially correct answers as the denominator, and the last two use initially incorrect answers; each pair sums to 100\%. Boldface marks the best value in each column within a model, including ties. Higher correct-answer preservation and repair rates are better ($\uparrow$), while lower regression and non-repair rates are better ($\downarrow$).}\label{tab:s5-method-transitions}
\setlength{\tabcolsep}{7pt}\renewcommand{\arraystretch}{1.06}
\begin{tabular}{llrrrr}\toprule Model & Method & $\checkmark\!\to\!\checkmark\uparrow$ & $\checkmark\!\to\!\times\downarrow$ & $\times\!\to\!\checkmark\uparrow$ & $\times\!\to\!\times\downarrow$ \\\midrule
DeepSeek Flash & ProgCo & \textbf{100.0\%} & \textbf{0.0\%} & 12.5\% & 87.5\% \\
 & ACE & 91.1\% & 8.9\% & 12.5\% & 87.5\% \\
 & SC2SE & 95.6\% & 4.4\% & \textbf{47.5\%} & \textbf{52.5\%} \\
\addlinespace[3pt]
DeepSeek Pro & ProgCo & \textbf{95.5\%} & \textbf{4.5\%} & 7.7\% & 92.3\% \\
 & ACE & 89.4\% & 10.6\% & 16.3\% & 83.7\% \\
 & SC2SE & \textbf{95.5\%} & \textbf{4.5\%} & \textbf{46.2\%} & \textbf{53.8\%} \\
\addlinespace[3pt]
Qwen 35B & ProgCo & \textbf{98.9\%} & \textbf{1.1\%} & 8.9\% & 91.1\% \\
 & ACE & 90.1\% & 9.9\% & 8.9\% & 91.1\% \\
 & SC2SE & 86.8\% & 13.2\% & \textbf{36.7\%} & \textbf{63.3\%} \\
\addlinespace[3pt]
GPT Luna & ProgCo & \textbf{95.0\%} & \textbf{5.0\%} & 3.1\% & 96.9\% \\
 & ACE & 82.5\% & 17.5\% & 3.8\% & 96.2\% \\
 & SC2SE & 82.5\% & 17.5\% & \textbf{36.2\%} & \textbf{63.8\%} \\
\addlinespace[3pt]
\bottomrule\end{tabular}\end{table}

SC2SE achieves the highest error-repair rate on all four models, indicating that the repair gains observed in the main text extend across base models. Correct-answer preservation varies by model: SC2SE and ProgCo tie on Pro, and ProgCo performs best on the other three. These metrics reveal different sources of benefit, with SC2SE's main advantage being the recovery of more previously incorrect answers.
\subsection{Cross-Dataset Skill Transfer}
\label{app:s5-transfer}

We evaluate skill transfer with DeepSeek Flash in a leave-one-dataset-out setting. Each of the five mathematics datasets serves as the target in turn. For each target, we pool the independently learned final libraries $L^{(4)}$ from the other four datasets and use DeepSeek Flash to jointly select 30 skills, preserving their original wording. Selection uses only source-skill content and prioritizes actionability, coverage, and complementarity. The construction strategy was selected based on exploratory evaluation results.

All five target-specific libraries are fixed before target answering. Each library guides initial answers using SC2SE's solver prompt, with model parameters and the library held fixed throughout evaluation. For each transfer answer, we compared the extracted answer with the reference. Base reuses the saved public initial answers. Generation uses non-thinking mode, temperature 0, and an 8,192-token output limit. The rendered skill guidance is limited to 8,000 tokens. Source libraries, selected skills, prompts, and question-level outputs and scores are retained for release following publication acceptance.

\begin{figure}[!htbp]
\centering
\includegraphics[width=.92\linewidth]{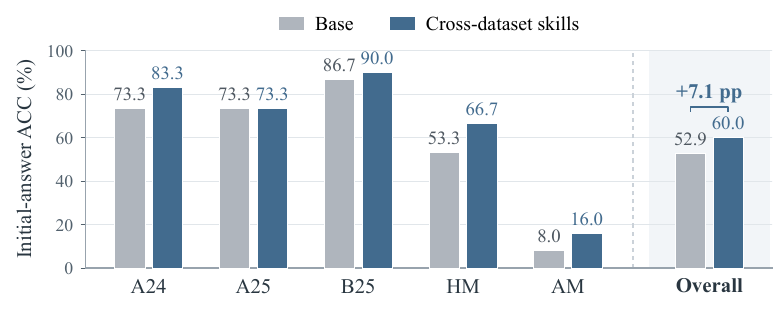}
\caption{Leave-one-dataset-out initial-answer ACC (\%) on DeepSeek Flash. Overall denotes pooled accuracy across the five target datasets; pp denotes percentage points.}
\label{fig:s5-transfer}
\end{figure}

Cross-dataset skill-assisted initial answers reach 60.0\% ACC, compared with 52.9\% for Base (Figure~\ref{fig:s5-transfer}), a gain of 7.1 percentage points. Accuracy improves on four datasets and is unchanged on the fifth. These results support the reuse of learned skills across mathematics datasets.

\par\begingroup\noindent\ignorespaces
\subsubsection{Transfer across years}
The cross-dataset test held out one entire dataset at a time. To test whether the learned skills transfer to new problems from a later year, we evaluated DeepSeek Flash\textsuperscript{*} and GPT Luna.\footnote{By the time we ran these tests, DeepSeek had updated its API and the Flash version used in the submission could no longer be selected. DeepSeek Flash\textsuperscript{*} denotes the updated version. DeepSeek Flash denotes the version before the update.} Each model pooled its own skills learned from the five source datasets. We then fixed each library and tested it on new problems from AIME 2026 and HMMT February 2026~\cite{dekoninck2026matharena}. The empty and pooled libraries used the same correction procedure.
\par\smallskip\noindent\begin{minipage}{\linewidth}\centering
\captionof{table}{Accuracy (\%) on AIME 2026 and HMMT February 2026 with the skill library fixed before testing.}\label{tab:sc-year}
\small\setlength{\tabcolsep}{4pt}
\begin{tabular}{@{}lrrrr@{}}\toprule
Model & \shortstack[r]{Initial,\\empty library} & \shortstack[r]{Initial,\\pooled library} & \shortstack[r]{After correction,\\empty library} & \shortstack[r]{After correction,\\pooled library} \\
\midrule
DeepSeek Flash\textsuperscript{*} & 63.49 & 69.84 & 80.95 & 84.13 \\
GPT Luna & 23.81 & 30.16 & 50.79 & 57.14 \\
\bottomrule\end{tabular}\end{minipage}\par\smallskip
In Table~\ref{tab:sc-year}, the pooled library improved initial accuracy by 6.35 percentage points for both models. After correction, the gain remained 6.35 points for GPT Luna and narrowed to 3.17 points for DeepSeek Flash\textsuperscript{*}. The skill library directly guides the solver's initial answer. Both groups then use the same corrector to check each step and revise the solution. The empty-library group can also fix errors in its initial answers at this stage.
\par\endgroup

\par\begingroup\noindent\ignorespaces
\subsection{Skill accumulation methods and role calibration}
SkillOpt proposes skill edits from scored training trajectories and uses scores on a separate validation set to select updates. SkillAudit compares how the same task is performed with and without skills and uses this comparison to revise the skills~\cite{yang2026skillopt,gao2026skillaudit}.

At the time of this comparison, we had not found a publicly available, runnable implementation of SkillAudit from its authors. We also evaluated EvoLib, which extracts knowledge from problem solving for use on later problems~\cite{xu2026evolib}. Table~\ref{tab:sc-evolib} reports the four-model averages and the additional results on DeepSeek Flash\textsuperscript{*} separately. In the additional comparison, we scored the final answers produced by each method's own learning and answering procedure.
\par\smallskip\noindent\begin{minipage}{\linewidth}\centering
\captionof{table}{Final accuracy of skill accumulation methods. The four-model means and the additional single-model comparison are reported separately.}\label{tab:sc-evolib}
\small\setlength{\tabcolsep}{4pt}
\begin{tabular}{@{}lrr@{}}\toprule
Evaluation & Method & Accuracy (\%) \\
\midrule
Four-model mean & DC & 41.9 \\
 & ACE & 43.4 \\
 & SC2SE & 62.2 \\
DeepSeek Flash\textsuperscript{*} & EvoLib & 67.1 \\
 & SC2SE & 77.6 \\
\bottomrule\end{tabular}\end{minipage}\par\smallskip
On DeepSeek Flash\textsuperscript{*}, SC2SE achieved 77.6\% accuracy, 10.6 percentage points above EvoLib's 67.1\%.

To measure the effect of role calibration on skill use, we compared calibration on and off using DeepSeek Flash\textsuperscript{*} on five datasets. Both groups used the same shared initial answers, with the random seed fixed at 42. With calibration off, the system skipped the role checks before and after skill aggregation. All other settings were the same.
\par\smallskip\noindent\begin{minipage}{\linewidth}\centering
\captionof{table}{Role calibration ablation on DeepSeek Flash\textsuperscript{*}. The last row gives the gain in percentage points.}\label{tab:sc-role}
\small\setlength{\tabcolsep}{4pt}
\begin{tabular}{@{}lrr@{}}\toprule
Role calibration & Initial accuracy & Accuracy after correction \\
\midrule
Off & 57.6\% & 75.3\% \\
On & 65.9\% & 77.6\% \\
Gain with calibration on & $+8.2$ & $+2.4$ \\
\bottomrule\end{tabular}\end{minipage}\par\smallskip
In Table~\ref{tab:sc-role}, enabling role calibration increased initial accuracy by 8.2 percentage points and accuracy after correction by 2.4 points. The skills directly guide the solver's initial answer. The corrector does not read the skill library. The gain after correction may reflect some additional correct initial answers remaining correct after verification.

\subsection{Paired confidence intervals for the main results and gains from skills}
We resampled problems with replacement within each of the five datasets, keeping the number of problems per dataset fixed. In each of 50,000 replicates, we used the same sampled problem IDs for all methods and all four models. Table~\ref{tab:sc-base-ci} gives the change in accuracy relative to the shared initial answers. We computed differences using unrounded accuracies. The experiments used a fixed random seed of 42, so the intervals measure sensitivity to the choice of test problems. Changing the seed would require learning and evaluating the skill library again and then answering the problems with the new library.
\par\smallskip\noindent\begin{minipage}{\linewidth}\centering
\captionof{table}{Four-model mean accuracy and its change relative to the shared initial answers. The last column gives the paired 95\% confidence interval for the change in accuracy, in percentage points.}\label{tab:sc-base-ci}
\small\setlength{\tabcolsep}{4pt}
\begin{tabular*}{\linewidth}{@{\extracolsep{\fill}}clrrr@{\,}l@{}}\toprule
Group & Method & Accuracy (\%) & Change (pp) & \multicolumn{2}{c}{95\% CI} \\
\midrule
Baseline & Shared initial answers (Base) & 42.2 & --- & \multicolumn{2}{c}{---} \\
\midrule
\multirow{6}{*}{\footnotesize\shortstack{Experience\\and process\\guidance}} & Dynamic Cheatsheet & 41.9 & $-0.3$ & $[-3.8,$ & $3.2]$ \\
 & ACE & 43.4 & $+1.2$ & $[-1.2,$ & $3.5]$ \\
 & TrigReason & 42.2 & $0.0$ & $[-2.9,$ & $3.1]$ \\
 & SpecReason & 41.8 & $-0.4$ & $[-3.5,$ & $2.6]$ \\
 & ConciseHint & 37.5 & $-4.7$ & $[-8.1,$ & $-1.3]$ \\
\cmidrule(l){2-6}
 & SC2SE initial answers with skills & 46.2 & $+4.0$ & $[0.7,$ & $7.4]$ \\
\midrule
\multirow{9}{*}{\footnotesize\shortstack{Answer\\revision and\\selection}} & Reflex & 46.9 & $+4.7$ & $[2.9,$ & $6.5]$ \\
 & Self-Refine & 51.0 & $+8.8$ & $[6.3,$ & $11.5]$ \\
 & Self-Reflection & 47.4 & $+5.1$ & $[3.1,$ & $7.4]$ \\
 & CheckList & 46.5 & $+4.3$ & $[2.2,$ & $6.5]$ \\
 & ProgCo & 45.6 & $+3.4$ & $[1.8,$ & $5.0]$ \\
 & ProgCo-Py & 49.9 & $+7.6$ & $[5.3,$ & $10.0]$ \\
 & Self-Consistency & 46.8 & $+4.6$ & $[1.5,$ & $7.8]$ \\
\cmidrule(l){2-6}
 & SC2SE no-skill reference, after correction & 61.8 & $+19.6$ & $[16.0,$ & $23.2]$ \\
 & Full SC2SE, after correction & 62.2 & $+20.0$ & $[15.7,$ & $24.4]$ \\
\bottomrule\end{tabular*}\end{minipage}\par\smallskip
Full SC2SE improved mean accuracy over the shared initial answers by 20.0 percentage points, with a 95\% confidence interval of $[15.7,24.4]$. After both groups underwent correction, the four-model mean difference between the full method and the no-skill reference was $+0.4$ percentage points, with a 95\% confidence interval of $[-2.6,3.5]$.

Table~\ref{tab:sc-skill-ci} gives the individual results for Flash, Pro, and Qwen 35B. We resampled problems within each dataset, drawing the results with and without skills together for each problem, and computed the accuracy difference.
\par\smallskip\noindent\begin{minipage}{\linewidth}\centering
\captionof{table}{Accuracy gains from using skills and paired 95\% confidence intervals (percentage points). Initial accuracy is compared with the shared initial answers, and accuracy after correction with the independently implemented no-skill reference.}\label{tab:sc-skill-ci}
\small\setlength{\tabcolsep}{4pt}
\begin{tabular}{@{}lrr@{}}\toprule
Model & Initial answer & After correction \\
\midrule
DeepSeek Flash & $+5.9\ [0.0,11.8]$ & $+2.9\ [-2.9,8.8]$ \\
DeepSeek Pro & $+5.3\ [-1.2,11.8]$ & $+4.1\ [-3.5,11.8]$ \\
Qwen 35B & $+2.4\ [-4.1,9.4]$ & $-0.6\ [-6.5,5.3]$ \\
Three-model mean & $+4.5\ [0.6,8.4]$ & $+2.2\ [-1.4,5.9]$ \\
\bottomrule\end{tabular}\end{minipage}\par\smallskip
Using the skill library increased initial accuracy by 4.5 percentage points on average across the three models. The 95\% confidence interval for the mean gain lies entirely above zero. Mean accuracy after correction was 2.2 percentage points higher with the skill library, and its confidence interval includes zero.
\par\endgroup

\section{Data, Evaluation Protocol, and Experimental Configuration}
\label{app:s5-protocol}
\label{app:s5-config-environment}

\subsection{Data, Models, and Shared Initial Answers}
\begin{table}[!htbp]\centering\small
\caption{Datasets and fixed evaluation sizes.}\label{tab:s5-dataset-setup}
\setlength{\tabcolsep}{8pt}
\begin{tabular}{llr}\toprule
Short name & Dataset & Questions \\\midrule
A24 & AIME 2024 & 30\\
A25 & AIME 2025 & 30\\
B25 & BRUMO 2025 & 30\\
HM & HMMT February 2025 & 30\\
AM & AMO-Bench & 50\\\bottomrule
\end{tabular}\end{table}
Problem sources are provided in the experimental setup in the main text and the corresponding dataset references. Each model maintains a separate skill library for each of the five datasets, with 170 problems in total; the problems and denominators are fixed across methods. Learning and evaluation in the main experiments use the same fixed problem pool, so those results reflect same-pool test-time adaptation.

The full names of the four base models are given in Section~\ref{sec:s5-exp-setup}. Base denotes the shared initial answers for each model. The first round of SC2SE and the baselines that reuse shared initial answers use the same complete answers and scores for that model. Skill-assisted initial answers are generated anew using the final skill library. The current implementation inserts the titles and solution guidance of all skills into the system prompt in library order, with the problem supplied separately.

A model's ACC is the total number of correct answers across the five datasets divided by 170, and Mean in the main table is the equally weighted average across the four models. Means and gains are computed from unrounded correct-answer counts and then reported to one decimal place.

\subsection{Key Experimental Settings}

Fair comparison primarily relies on consistent base models, problem pools, shared initial answers, and ACC evaluation criteria. The four agents share the current base model and differ in their prompts and responsibilities. The table below lists the key settings needed to interpret SC2SE's results; engineering details such as timeouts, retries, and concurrency are recorded in the implementation and run records.

\begin{table}[!htbp]\centering\small
\caption{Key experimental settings for SC2SE.}\label{tab:s5-config-environment}
\setlength{\tabcolsep}{5pt}\renewcommand{\arraystretch}{1.12}
\begin{tabularx}{\linewidth}{@{}p{.27\linewidth}X@{}}\toprule
Configuration & Setting\\\midrule
Generation & Non-thinking mode; temperature 0 for solving and correction\\
Output budget & Up to 8,192 tokens for skill-related calls; shared initial answers, memory updates, and dynamic compression retain their respective budgets\\
Random seed & 42 for skill updates and trajectory shuffling\\
Learning and evaluation & Four update rounds starting from an empty library; evaluation with the final library $L^{(4)}$ fixed\\
Correction rounds & The round parameter is set to 3 for both SC2SE and the correction baselines\\
Feedback & SC2SE learns from its own verification and correction; ground-truth answers are used only to report ACC\\\bottomrule
\end{tabularx}\end{table}

Each method retains its own procedure. ACE updates experience using ground-truth feedback, and Dynamic Cheatsheet's memory-update budget can extend to 16,384 tokens. Skill-assisted initial and corrected results are reported separately. Call and computation budgets follow each method's procedure, and SC2SE's additional learning costs are reported in Appendix~\ref{app:s5-cost}.

\subsection{Runtime Environment and Reproducibility Materials}

Flash, Pro, and Luna are accessed through their respective model APIs; SC2SE's Qwen 35B runs locally in FP8 on an NVIDIA A800. Both locally deployed and API-based main experiments are run from hosts with AMD EPYC 7413 CPUs, with an allocation of 32 vCPUs and a memory limit of 256 GiB.

Answers, skills, scores, and configurations are saved, and state transitions are computed by pairing per-problem records using problem IDs. Code is available at \url{https://github.com/TicusFFF/SC2SE}.

\section{Skill Growth and Updates}
\label{app:s5-skills}
\label{app:s5-stability}
\label{sec:s5-skill-analysis}

This section provides further details on how skill libraries are constructed and maintained, and on performance changes across the two answering stages with the final library.

\subsection{Skill Growth and Differences across Datasets}
\begin{figure}[!tbp]\centering
\includegraphics[width=\linewidth]{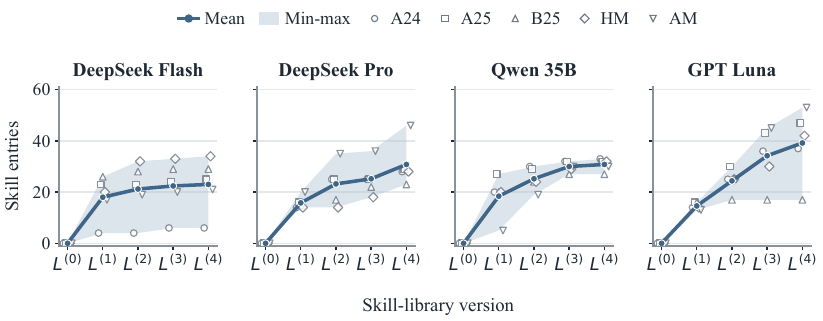}
\caption{Skill growth for the four models. The blue line is the equally weighted mean number of skill entries across the five datasets, and the shaded area spans their minimum and maximum counts. Gray markers show the original values for each dataset, with small horizontal offsets to prevent overlap; all panels share the same vertical scale.}
\label{fig:s5-skill-growth}\label{fig:s5-skill-turnover}\end{figure}
All four models continue accumulating experience after constructing their libraries in the first round, but library sizes gradually diverge across datasets within each model. This indicates that skill updates follow different accumulation paths depending on the task. Together with the answer-performance curves in the main text, these results allow further examination of how the accumulated experience is used in solving problems.

\subsection{Content Maintenance and Changes in Answer Correctness}
\begin{table}[!htbp]\centering\small
\caption{Skill updates and changes in answer correctness for the four models. (a) Initial construction and subsequent updates of skill entries; (b) changes across the two answering stages with the final skill library.}\label{tab:s5-update-audit}
\setlength{\tabcolsep}{6pt}\renewcommand{\arraystretch}{1.06}
\textbf{(a) Skill-entry updates (counts)}\par\smallskip
\begin{tabular}{lrrr}\toprule
Model & Initial additions & Later additions & Later removals \\
& $L^{(0)}\!\rightarrow\!L^{(1)}$ & $L^{(1)}\!\rightarrow\!L^{(4)}$ & $L^{(1)}\!\rightarrow\!L^{(4)}$ \\\midrule
DeepSeek Flash & 90 & 29 & 4 \\
DeepSeek Pro & 79 & 80 & 5 \\
Qwen 35B & 92 & 66 & 4 \\
GPT Luna & 73 & 127 & 4 \\
\bottomrule\end{tabular}
\par\medskip\textbf{(b) Two-stage changes with the final skill library}\par\smallskip
\begin{tabular}{lrrrrrr}\toprule
& \multicolumn{3}{c}{Base $\rightarrow$ Skill initial} & \multicolumn{3}{c}{Skill initial $\rightarrow$ Corrected} \\
\cmidrule(lr){2-4}\cmidrule(lr){5-7}
Model & Repair (\%) & Regression (\%) & Net (pp) & Repair (\%) & Regression (\%) & Net (pp) \\\midrule
DeepSeek Flash & 11.2 & 5.3 & +5.9 & 14.7 & 0.6 & +14.1 \\
DeepSeek Pro & 12.4 & 7.1 & +5.3 & 24.1 & 2.9 & +21.2 \\
Qwen 35B & 11.8 & 9.4 & +2.4 & 7.6 & 0.0 & +7.6 \\
GPT Luna & 10.6 & 8.2 & +2.4 & 21.2 & 0.0 & +21.2 \\
\bottomrule\end{tabular}
\par\smallskip\begin{minipage}{.96\linewidth}\small Later additions and removals are summed over three consecutive updates; the same entry may be counted more than once, and rewriting may count as one addition and one removal. Repair/Regression denote incorrect-to-correct/correct-to-incorrect transitions as percentages of all 170 problems per model; Net is their difference in percentage points (pp), computed before rounding. Entry counts track changes to the skill library; answer transitions show which problems changed from incorrect to correct or vice versa.\end{minipage}
\end{table}

Table~\ref{tab:s5-update-audit} shows that maintenance after initial library construction still consists mainly of adding entries, with few removals; the number of subsequent additions varies substantially across models. For answer correctness, skill-assisted initial answers yield net gains over shared initial answers for every model, and further correction yields additional gains, indicating that skill guidance and verification and revision of the current answer play complementary roles. Entry counts describe library maintenance, whereas per-problem changes describe answer outcomes; the two should be interpreted jointly rather than interchangeably.

\par\begingroup\noindent\ignorespaces
\subsubsection{Changes in Qwen's initial answers on AIME 2025}
On AIME 2025 and AMO-Bench, Qwen's initial accuracy was lower with the final skill library than with the empty library. Across all five datasets, each of the four library versions improved initial accuracy over the empty library. Table~\ref{tab:sc-qwen} shows both sets of results after each update.
\par\smallskip\noindent\begin{minipage}{\linewidth}\centering
\captionof{table}{Qwen 35B's initial accuracy (\%) after each skill library update.}\label{tab:sc-qwen}
\small\setlength{\tabcolsep}{4pt}
\begin{tabular}{@{}lrrrrr@{}}\toprule
Test set & Empty library & Update 1 & Update 2 & Update 3 & Update 4 \\
\midrule
All five datasets & 53.5 & 54.7 & 55.3 & 55.3 & 55.9 \\
AIME 2025 subset & 60.0 & 60.0 & 63.3 & 66.7 & 53.3 \\
\bottomrule\end{tabular}\end{minipage}\par\smallskip
From the empty to the final library, 6.7\% of AIME 2025 problems changed from incorrect to correct and 13.3\% from correct to incorrect. For example, a digit arrangement problem required listing combinations of four digits summing to 18. Qwen answered correctly with the empty library and after each of the first three updates, but omitted $\{1,4,5,8\}$ on its final attempt and thus missed a class of arrangements.

The fourth update revised a geometric pairing rule. An earlier solution had double-counted pairings along a diameter. The revised rule explicitly states that “there is only one way to pair along a diameter,” and the model cited this guidance in its solution. It answered this geometry problem correctly in both of the last two rounds. Changes in initial answers on other problems may reflect the influence of the updated prompt on the reasoning or variation when the model answers again.

Initial accuracy on AIME 2025 peaked after the third update, while overall accuracy across the five datasets peaked after the fourth. In future work, independent validation problems could be used to track library performance across updates, decide when to stop updating, and retain the version that performs better on validation.
\par\endgroup

\section{Computational Cost and Long-Trajectory Compression}
\label{app:s5-cost}
\label{sec:s5-verification-cost}

Using DeepSeek Flash and DeepSeek Pro as examples, this section reports the time required for skill learning and the effects of context compression on long trajectories, showing the time breakdown by phase and changes in request length before and after compression.

\Needspace{18\baselineskip}
\subsection{Learning Time and Phase Breakdown}
\begin{figure}[!tp]\centering
\includegraphics[width=\linewidth]{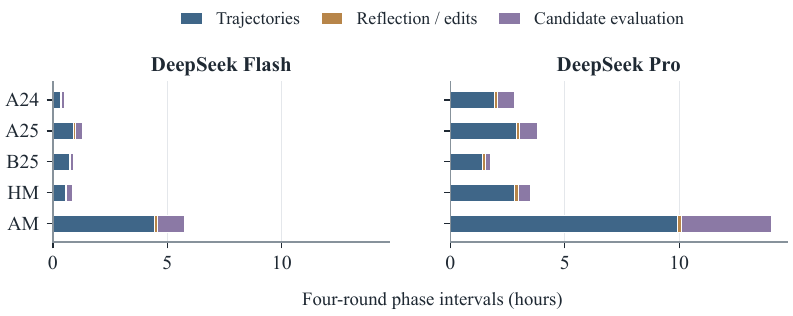}
\caption{Time spent in each phase of four-round learning for DeepSeek Flash and Pro (hours). Times are recorded in their respective runtime environments, and a shared horizontal axis shows the phase breakdown. Datasets are run in parallel, and times are reported individually.}
\label{fig:s5-phase-cost}\end{figure}
\begin{wraptable}[11]{r}{.54\textwidth}
\begingroup
\renewenvironment{table}[1][]{}{}
\begin{table}[!htbp]\centering\small
\caption{Recorded time for learning and final-library evaluation (minutes).}\label{tab:s5-recorded-time}
\setlength{\tabcolsep}{10pt}
\begin{tabular}{lrr}\toprule Dataset & DeepSeek Flash & DeepSeek Pro \\\midrule
A24 & 40.2 & 185.3 \\
A25 & 85.1 & 329.9 \\
B25 & 66.6 & 118.3 \\
HM & 61.6 & 266.4 \\
AM & 407.4 & 937.2 \\
\bottomrule\end{tabular}\end{table}

\endgroup
\end{wraptable}
Most time is spent generating learning trajectories and evaluating candidate libraries, with longer phase times on AM. This indicates that model calls for solving and verification are the main sources of learning cost. The phase plot covers four learning rounds, while Table~\ref{tab:s5-recorded-time} separately reports the combined time for skill learning and final-library evaluation.

The table summarizes the time for skill learning and final-library evaluation from each dataset's run records, in minutes.
\WFclear

\Needspace{5\baselineskip}
\subsection{Effects of Request-Context Compression}
\label{app:s5-compression}
\begin{figure}[!htb]
\centering
\includegraphics[width=.60\linewidth]{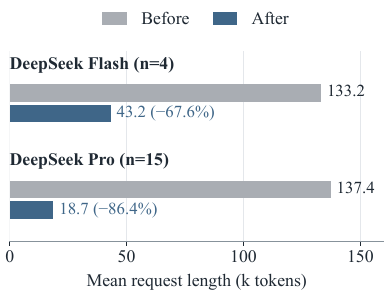}
\caption{Context compression for the two DeepSeek models. Each group shows mean request lengths before and after compression over all recorded operations (thousands of tokens), with $n$ denoting the number of operations. The overall context reduction ratio is shown on the right; the measured quantity is request length.}
\label{fig:s5-compression-audit}
\end{figure}
Figure~\ref{fig:s5-compression-audit} directly compares request lengths at the point when compression is triggered with their post-compression lengths. Each group aggregates all recorded operations for that model, using mean lengths to show changes in context load. The reduction ratio is calculated as the total reduction divided by the total pre-compression length.

All 4 operations for Flash and 15 for Pro are included, including one with a near-zero reduction. For both models, mean request length is substantially shorter after compression, indicating that selective compression can reduce the context occupied by long trajectories and provide more compact inputs for subsequent reflection on experience.

Records of individual compression operations are retained for release following publication acceptance.
\WFclear

\par\begingroup\noindent\ignorespaces
\subsection{Mean cost per problem by method}
The preceding results report learning time and the lengths of requests that triggered compression. Table~\ref{tab:sc-cost} compares the model calls and tokens used by each method on DeepSeek Flash.
\par\smallskip\noindent\begin{minipage}{\linewidth}\centering
\captionof{table}{Mean cost per problem for DeepSeek Flash across five datasets. Total tokens include both input and output. Some token counts were estimated from run logs.}\label{tab:sc-cost}
\small\setlength{\tabcolsep}{4pt}
\begin{tabular}{@{}lrrr@{}}\toprule
Method & Accuracy (\%) & \shortstack{Model calls\\per problem} & \shortstack{Total tokens\\(k/problem)} \\
\midrule
Reflex & 60.6 & 3 & 19.4 \\
Self-Refine & 62.4 & 6 & 36.0 \\
Self-Reflection & 57.1 & 3 & 22.2 \\
CheckList & 56.5 & 4 & 20.0 \\
Self-Consistency & 60.0 & 5 & 15.9 \\
Dynamic Cheatsheet & 55.9 & 2.29 & 52.1 \\
ACE & 54.1 & 5.38 & 54.2 \\
TrigReason & 54.1 & 95.46 & 202.6 \\
SpecReason & 56.5 & 207.38 & 451.0 \\
ConciseHint & 55.3 & 7.93 & 13.7 \\
ProgCo & 58.8 & 7.82 & 57.2 \\
ProgCo-Py & 63.5 & 48.55 & 17,004.5 \\
SC2SE & 72.9 & 138.29 & 1,055.3 \\
\bottomrule\end{tabular}\end{minipage}\par\smallskip
SC2SE outperformed Self-Refine by 10.6 percentage points. Most of the additional cost came from learning skills and evaluating candidate libraries. Compared with ProgCo-Py, which also uses Python, SC2SE achieved 9.4 percentage points higher accuracy using 6.2\% as many total tokens per problem. When skill learning was included, SC2SE used more model calls.

SC2SE moves directly to correction after the first failed step and skips the remaining checks. It reuses a successful result for identical tool requests on the same problem. At the soft limit on consecutive tool calls, it prompts the model to answer using the results so far. At the hard limit, it ends the current round of calls. In Figure~\ref{fig:s5-compression-audit}, the four Flash requests that triggered compression fell from 133,200 to 43,200 tokens on average.

\subsection{Accuracy under the same model-call and tool budgets}\label{app:sc-budgets}
SC2SE, ProgCo-Py, and Self-Refine started from the same initial answers and used DeepSeek Flash\textsuperscript{*} for subsequent calls. We replayed the runs on five datasets, took the last complete answer to each problem at each budget, and computed accuracy. The SC2SE budget includes skill learning, evaluation of candidate libraries, and answer correction. Shared costs were divided among the problems within each dataset. Scoring calls were counted separately. For Self-Refine, we used the recorded eight-round correction run.

With at most 250 model calls and 68 Python executions per problem, accuracy was 77.6\% for SC2SE, 67.1\% for ProgCo-Py, and 65.3\% for Self-Refine. Based on unrounded accuracies, SC2SE outperformed ProgCo-Py, the stronger of the two baselines, by 10.6 percentage points. With the limits reduced to 64 model calls and 16 Python executions, accuracy was 76.5\%, 65.9\%, and 65.3\%, respectively.

Tables~\ref{tab:sc-calls} and~\ref{tab:sc-python} cap model calls and Python executions separately. When only model calls were capped, Self-Refine had the highest accuracy at 16 calls per problem. At 32 calls, SC2SE reached 73.5\%, compared with 65.3\% for both baselines. When only Python executions were capped, SC2SE was more accurate at every limit in Table~\ref{tab:sc-python} than ProgCo-Py, which also uses Python (Figure~\ref{fig:sc-budget}).
\par\smallskip\noindent\begin{minipage}{\linewidth}\centering
\captionof{table}{Accuracy (\%) when only model calls per problem are capped.}\label{tab:sc-calls}
\small\setlength{\tabcolsep}{4pt}
\begin{tabular}{@{}lrrr@{}}\toprule
Model-call limit & Self-Refine & ProgCo-Py & SC2SE \\
\midrule
16 & 65.3 & 60.0 & 54.7 \\
32 & 65.3 & 65.3 & 73.5 \\
64 & 65.3 & 67.1 & 78.2 \\
128 & 65.3 & 67.1 & 78.2 \\
240 & 65.3 & 67.1 & 77.6 \\
250 & 65.3 & 67.1 & 77.6 \\
\bottomrule\end{tabular}\end{minipage}\par\smallskip
\par\smallskip\noindent\begin{minipage}{\linewidth}\centering
\captionof{table}{Accuracy (\%) when only Python executions per problem are capped.}\label{tab:sc-python}
\small\setlength{\tabcolsep}{4pt}
\begin{tabular}{@{}lrr@{}}\toprule
Python execution limit & ProgCo-Py & SC2SE \\
\midrule
4 & 57.6 & 62.4 \\
8 & 61.8 & 74.7 \\
16 & 65.9 & 77.1 \\
32 & 67.1 & 78.2 \\
64 & 67.1 & 77.1 \\
68 & 67.1 & 77.6 \\
\bottomrule\end{tabular}\end{minipage}\par\smallskip
\par\smallskip\noindent\begin{minipage}{\linewidth}\centering
\includegraphics[width=.9\linewidth,height=.28\textheight,keepaspectratio]{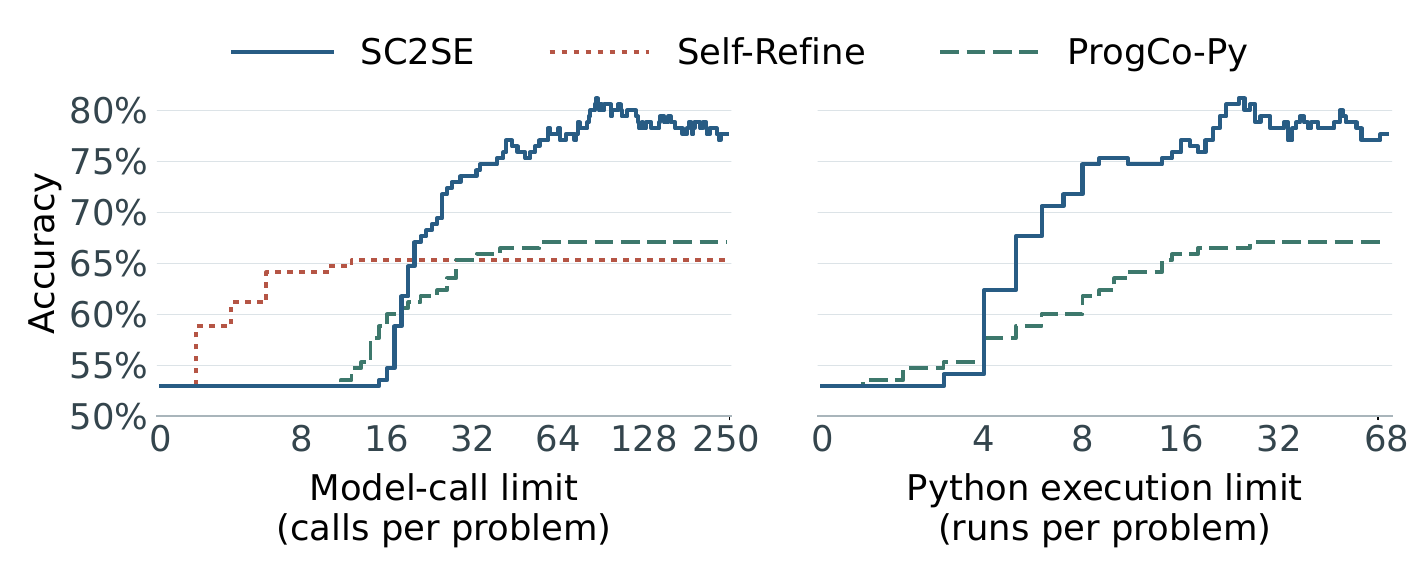}
\captionof{figure}{Budget replay on DeepSeek Flash\textsuperscript{*}. The left panel limits only model calls and the right panel limits only Python executions.}\label{fig:sc-budget}
\end{minipage}\par\smallskip

\subsection{Gains from additional correction rounds}
Budget replay measures how the recorded runs perform under the same call limits. To see how much the baselines gained from actually running additional correction rounds, we compared accuracy by round. All three baselines in Table~\ref{tab:sc-rounds} gained the most in round 1. Accuracy changes from the preceding round ranged from 3.5 to 7.1 percentage points in round 1 and 0.0 to 1.2 points in round 3.
\par\smallskip\noindent\begin{minipage}{\linewidth}\centering
\captionof{table}{Baseline accuracy (\%) by round on DeepSeek Flash. Parentheses give the change from the previous round in percentage points.}\label{tab:sc-rounds}
\small\setlength{\tabcolsep}{4pt}
\begin{tabular}{@{}lrrrr@{}}\toprule
Method & Initial answer & Round 1 & Round 2 & Round 3 \\
\midrule
Self-Refine & 52.9 & 59.4 ($+6.5$) & 61.2 ($+1.8$) & 62.4 ($+1.2$) \\
ProgCo & 52.9 & 56.5 ($+3.5$) & 57.6 ($+1.2$) & 58.8 ($+1.2$) \\
ProgCo-Py & 52.9 & 60.0 ($+7.1$) & 63.5 ($+3.5$) & 63.5 ($+0.0$) \\
\bottomrule\end{tabular}\end{minipage}\par\smallskip
We also tested Self-Refine on DeepSeek Flash\textsuperscript{*} using the same problems and shared initial answers. In each round, it first generated feedback and then revised the solution. Table~\ref{tab:sc-eight} gives accuracy and cumulative cost from rounds 0 through 8. Figure~\ref{fig:sc-eight} shows how accuracy changed across rounds.
\par\smallskip\noindent\begin{minipage}{\linewidth}\centering
\captionof{table}{Self-Refine's accuracy by round and cumulative cost per problem on DeepSeek Flash\textsuperscript{*}. Cumulative counts include only calls and tokens used after the shared initial answer.}\label{tab:sc-eight}
\small\setlength{\tabcolsep}{4pt}
\begin{tabular}{@{}lrrrr@{}}\toprule
Round & Accuracy (\%) & \shortstack{Gain over previous\\round (pp)} & \shortstack{Cumulative calls\\per problem} & \shortstack{Cumulative tokens\\(k/problem)} \\
\midrule
0 & 52.9 & --- & 0 & 0.0 \\
1 & 58.8 & $+5.9$ & 2 & 12.6 \\
2 & 61.2 & $+2.4$ & 4 & 25.3 \\
3 & 64.1 & $+2.9$ & 6 & 37.4 \\
4 & 64.1 & $+0.0$ & 8 & 48.7 \\
5 & 64.7 & $+0.6$ & 10 & 59.9 \\
6 & 65.3 & $+0.6$ & 12 & 71.4 \\
7 & 65.3 & $+0.0$ & 14 & 82.5 \\
8 & 65.3 & $+0.0$ & 16 & 93.9 \\
\bottomrule\end{tabular}\end{minipage}\par\smallskip
\par\smallskip\noindent\begin{minipage}{\linewidth}\centering
\includegraphics[width=.9\linewidth,height=.28\textheight,keepaspectratio]{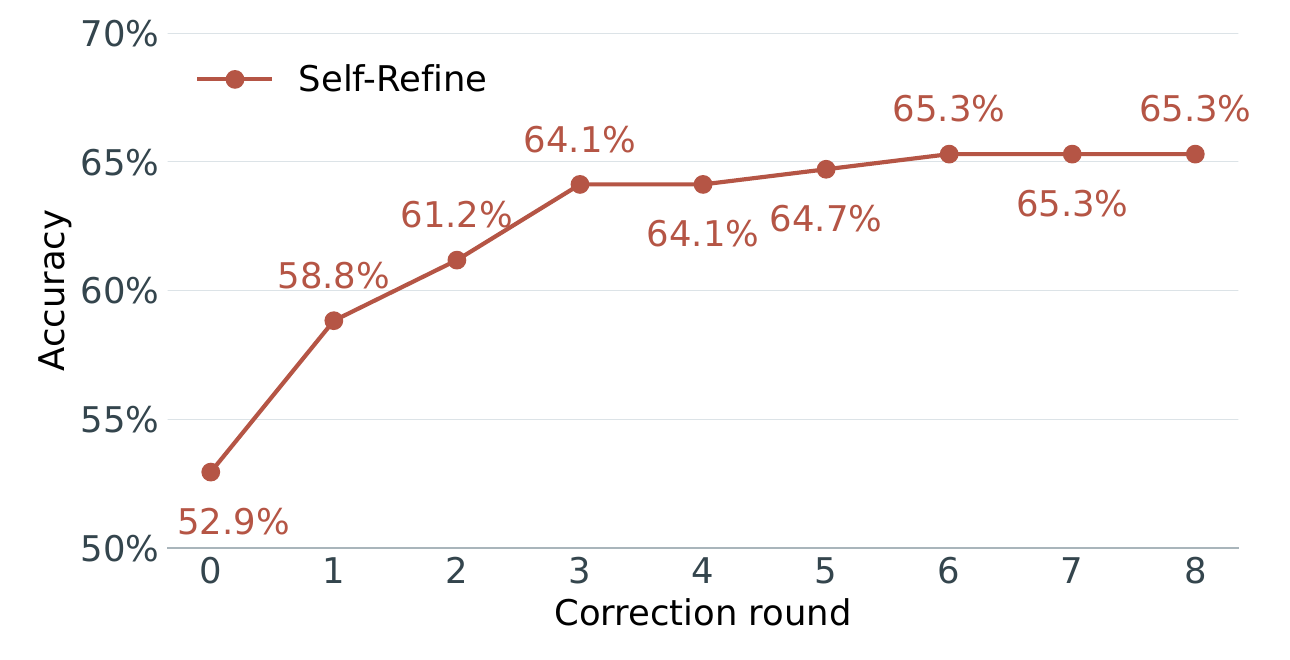}
\captionof{figure}{Self-Refine's accuracy by round on DeepSeek Flash\textsuperscript{*}. Round 0 is the shared initial answer.}\label{fig:sc-eight}
\end{minipage}\par\smallskip
Self-Refine gained 11.18 percentage points in the first three rounds and only 1.18 points in total over the next five. From rounds 3 to 8, cumulative model calls per problem rose from 6 to 16 and cumulative tokens per problem rose from 37,400 to 93,900. The first three rounds accounted for most of the accuracy gain over all eight rounds.
\par\endgroup

\section{Case Evidence and Agent Prompts}
\label{app:s5-role-verification}

This section supplements the case in the main text showing how correction experience becomes usable skills. We first present role-calibration execution records, then provide the evidence chain for correction, experience transformation, and skill reuse, and finally show the prompts used in the implementation to connect behavioral explanations to the actual interfaces.

\subsection{Role-Calibration Execution Records}
\begin{table}[!htbp]\centering\small
\caption{Role-calibration call records (event counts).}\label{tab:s5-role-usage}
\setlength{\tabcolsep}{8pt}
\begin{tabular}{lrrr}\toprule Model & Fresh checks & Reused checks & Repair attempts \\\midrule
DeepSeek Flash & 531 & 162 & 1 \\
DeepSeek Pro & 293 & 235 & 0 \\
Qwen 35B & 294 & 239 & 1 \\
GPT Luna & 512 & 58 & 0 \\
\bottomrule\end{tabular}\end{table}

Role calibration constrains the intended user of a skill: correction may refer to existing errors and feedback, whereas problem-solving skills must transform this experience into guidance that a model can use from the problem conditions alone. The table counts calibration events before and after aggregation; skills with identical content that have already passed the check can reuse the check result.

\par\begingroup\noindent\ignorespaces
For example, dividing $z^2=z$ by $z$ causes the solver to miss $z=0$. Before and after merging skills, the calibration agent checks whether the solver can use the following guidance from the new problem's conditions alone: “Before dividing by an expression that contains an unknown, first consider the case where the expression is zero.” In Table~\ref{tab:s5-role-usage}, a given skill can be checked more than once.
\par\endgroup

\Needspace{12\baselineskip}
\subsection{Evidence Chain from Correction to Reuse}
\begingroup
\small
\setlength{\tabcolsep}{8pt}
\setlength{\LTpre}{6pt}
\setlength{\LTpost}{8pt}
\setlength{\LTleft}{0pt}
\setlength{\LTright}{0pt}
\renewcommand{\arraystretch}{1.1}
\edef\SCcaseSavedTable{\number\value{table}}
\renewcommand{\theHtable}{sc2se.case.\arabic{table}}
\begin{longtable}{|>{\raggedright\arraybackslash}p{\dimexpr\linewidth-2\tabcolsep-2\arrayrulewidth\relax}|}
\hline
\rule{0pt}{17pt}\textbf{Full Case: From Missing Modular Roots to Skill Reuse}\\[5pt]
\endfirsthead
\hline
\rule{0pt}{17pt}\textbf{Full Case: From Missing Modular Roots to Skill Reuse (continued)}\\[5pt]
\endhead
\hline
\endfoot
\hline
\endlastfoot
This case shows how the model reused the full skill library on the same problem. We use Qwen 35B's solution to Problem 13 from the 2024 AIME I.\\[6pt]
\textbf{Original problem and initial answer.} Let $p$ be the smallest prime such that there exists a positive integer $n$ for which $n^4+1$ is divisible by $p^2$. Find the smallest positive integer $m$ such that $m^4+1$ is divisible by $p^2$.
\par\smallskip
With the empty skill library $L^{(0)}$, the model reuses the shared initial answer, which identifies $p=17$ but does not enumerate all candidate roots and gives a final answer of 134. This value satisfies the divisibility condition modulo 289 but is not the required smallest positive integer, so the answer is scored as incorrect.\\[6pt]
\textbf{Verification and revision.} Verification feedback identifies an incomplete candidate set and calls for re-enumerating the roots modulo 17 and lifting each root to find the global minimum. Following this feedback, the revised response changes the final answer to 110 and subsequently passes both re-verification and independent answer scoring.\\[6pt]
\textbf{Skill formation and addition to the library.} This problem and other failed trajectories in the same batch are jointly used for reflection, producing the skill \textbf{Lifting All Roots in Hensel's Lemma}. Its core guidance is:
\begin{quote}
When solving $f(x) \equiv 0 \pmod{p^k}$ by lifting solutions from $\pmod{p^{k-1}}$, you must first find ALL distinct roots of $f(x) \equiv 0 \pmod{p}$.
\end{quote}
This skill distills the specific error into a general problem-solving procedure: enumerate all roots before lifting. It passes the role check, reuses the existing check result after aggregation, and is retained verbatim in $L^{(1)}$, which contains 20 skills.\\[6pt]
\textbf{Subsequent reuse.} In the second answering round, this skill is included in the solver model's system prompt as part of $L^{(1)}$. The model re-enumerates and checks the candidate roots, obtaining 110, 134, 155, and 179, and answers with the minimum, 110, before further correction. The answer passes independent scoring.
\par\smallskip
This case illustrates experience reuse from detecting omitted candidates, to forming general enumeration guidance, to producing a correct initial answer in a later round.\\[6pt]
{\footnotesize The original trajectories still contain intermediate calculation errors; correctness here refers to the final answer. Complete outputs are retained for release following publication acceptance.}\\[5pt]
\end{longtable}
\setcounter{table}{\SCcaseSavedTable}
\endgroup

\subsection{Key Prompts for the Four Agents}
\label{app:s5-prompt-excerpts}

The following excerpts present key prompts from the implementation for the four roles: solving, stepwise correction, skill evolution, and role calibration. The input and output descriptions summarize each role's interface, and the English instructions are excerpted from the corresponding templates. Square brackets indicate skill content inserted at runtime. When a role involves multiple internal calls, the stage associated with each excerpt is identified. Complete templates are retained in the code.

\Needspace{20\baselineskip}
\begin{paperprompt}
\small
\setlength{\parindent}{0pt}
\setlength{\parskip}{3pt}
\textbf{Solver Agent}

\textbf{Input:} The current problem and skill library. Skill content is inserted into the system prompt, and the problem is supplied separately.

You are a mathematical reasoning agent.

\textit{[Current skill library]}

Solve the given mathematics problem carefully.

Use the skill document only as reusable problem-solving experience.\par
Do not treat the skill document as a source of the current problem's answer.\par
Do not copy problem-specific numbers, conclusions, or final answers from the skill unless you derive them again for the current problem.

Give a clear reasoning process and state the final answer clearly.

\textbf{Output:} A complete mathematical solution and an explicit final answer.
\end{paperprompt}

\begin{paperprompt}
\small
\setlength{\parindent}{0pt}
\setlength{\parskip}{3pt}
\textbf{Stepwise Correction Agent}

\textbf{Input:} The problem, current solution, and extracted answer; the revision stage additionally receives verification feedback.

\textbf{Verification-stage excerpt:}

Given a problem, a current solution response, and its extracted final answer, generate a forward mathematical verification flow for that response.

The flow should inspect the current solution response, identify the key mathematical claims, and verify those claims from the original problem conditions. It should also verify that the extracted final answer matches the complete target object required by the problem.

\textbf{Revision-stage excerpt:}

If the feedback is correct, revise the solution.

If the solution is correct and the feedback is caused by a weak verification flow, keep the solution and state why.

When the feedback identifies an incorrect intermediate claim, do not only patch that single line. Re-derive all downstream steps that depend on that claim and make sure the final answer follows from the corrected reasoning.

\textbf{Output:} A verification flow and feedback, together with a complete revised solution when needed.
\end{paperprompt}

\begin{paperprompt}
\small
\setlength{\parindent}{0pt}
\setlength{\parskip}{3pt}
\textbf{Skill Evolution Agent}

\textbf{Input:} A batch of solving and correction trajectories and the existing skill library. The excerpt below illustrates the reflection stage for failed trajectories.

For each trajectory, distinguish the Initial Response from all downstream Forward verification, feedback, tool execution, and revision records.

Use the problem, Initial Response, Forward evidence, and Revised Response, when available, to diagnose the first substantive mathematical failure in the Initial Response.

Convert each selected pattern into concise, actionable guidance that the initial mathematical solver can apply while solving a new problem.

Skills must generalize beyond the observed problems. Do not copy task-specific values, answers, names, or derivations.

\textbf{Output:} Structured skill-edit proposals, with a title and solution guidance for each skill. After aggregation, proposals are selected and executed within the allowed number of proposals per round.
\end{paperprompt}

\Needspace{22\baselineskip}
\begin{paperprompt}
\small
\setlength{\parindent}{0pt}
\setlength{\parskip}{3pt}
\textbf{Role Calibration Agent}

\textbf{Input:} Candidate skills and target-role requirements.

\textbf{Target-role excerpt:}

The sole user of the candidate Skill is a mathematics problem solver.

The analysis used to generate a candidate Skill may refer to Forward verification, feedback, and revision records, but the final Skill must transform that information into guidance that a mathematics problem solver can use independently, without mentioning or depending on such subsequent information.

\textbf{Repair-principle excerpt:}

Modify only content necessary for role cleanup. Preserve already role-consistent text as literally as possible. Do not polish, summarize, expand, add examples, or standardize style.

\textbf{Output:} Role-check decisions; when repair is needed, either replacement skills or a decision not to submit that repair. Calibration focuses on roles and information dependencies while preserving the original mathematical content and applicability conditions.
\end{paperprompt}

\end{document}